\documentclass[10pt,twocolumn,letterpaper]{article}

\usepackage[pagenumbers]{cvpr} %

\usepackage{cuted} %

\usepackage{currfile} %

\usepackage{caption} %

\usepackage{amsmath,amssymb}

\usepackage{graphicx}

\usepackage{booktabs}
\usepackage{tabularx}
\usepackage{adjustbox}

\usepackage{microtype}
\usepackage{xspace}
\usepackage{xcolor}
\usepackage{tikz} %
\usetikzlibrary{decorations.pathmorphing} %

\usepackage{comment}
\usepackage{algorithm}
\usepackage{algpseudocode}

\newcommand{\methodname}{\textup{\textsc{PacedNav}}\xspace}
\newcommand{\baseline}{\textit{geometric}\xspace}
\newcommand{\unpaced}{\textit{unpaced}\xspace}

\newcommand{\SupplementaryMaterial}{\textcolor{violet!60!black}{Supplementary Material}}

\definecolor{medalgold}{HTML}{F2C744}
\definecolor{medalsilver}{HTML}{BDBDBD}
\definecolor{medalbronze}{HTML}{C6874A}
\colorlet{tabfirst}{medalgold}
\colorlet{tabsecond}{medalsilver}
\colorlet{tabthird}{medalbronze}
\DeclareRobustCommand{\medaldot}[1]{\textcolor{#1}{\ensuremath{\bullet}}}
\definecolor{goalink}{HTML}{40434A}
\DeclareRobustCommand{\goalstar}[1]{\mbox{\ooalign{\hfil$\vcenter{\hbox{\scalebox{1.28}{\textcolor{goalink}{$\bigstar$}}}}$\hfil\cr\hfil$\vcenter{\hbox{\textcolor{#1}{$\bigstar$}}}$\hfil\cr}}}

\DeclareRobustCommand{\startring}{\tikz[baseline=-.6ex]\draw[goalink,line width=.3ex](0,0) circle (.55ex);}
\DeclareRobustCommand{\medal}[2]{#2\rlap{\ \medaldot{#1}}}
\newcommand{\first}[1]{\medal{tabfirst}{\textbf{#1}}}
\newcommand{\second}[1]{\medal{tabsecond}{#1}}
\newcommand{\third}[1]{\medal{tabthird}{#1}}
\newcommand{\medalkey}{The top three are marked with gold~\medaldot{tabfirst}, silver~\medaldot{tabsecond} and bronze~\medaldot{tabthird} medals. }  %

\definecolor{trail}{RGB}{235,60,20}

\colorlet{toolink}{goalink}
\definecolor{toolinteraction}{RGB}{230,159,0}
\definecolor{toolmemory}{RGB}{128,80,170}
\definecolor{toolperception}{RGB}{0,150,166}

\renewcommand{\paragraph}[1]{\vspace{.25em}\noindent\textbf{#1}}

\usepackage{soul}
\setuldepth{foobar}

\makeatletter
\patchcmd{\NAT@citexnum}
  {{\reset@font\bfseries?}}
  {{\reset@font\bfseries\textcolor{red}{\detokenize\expandafter{\@citeb}}}\ignorespaces}
  {}
  {\PackageWarning{preamble}{Could not patch natbib's undefined-citation output}}
\makeatother

\AtBeginDocument{%
  \pdfstringdefDisableCommands{%
  }%
}

\definecolor{cvprblue}{rgb}{0.21,0.49,0.74}
\usepackage[pagebackref,breaklinks,colorlinks,allcolors=cvprblue]{hyperref}

\def\confName{CVPR}
\def\confYear{2027}

\title{{\LARGE Pace Your Tokens} \\ Efficient Embodied Search in Open-world Indoor Scenes}

\author{
Maria Taktasheva$^{1}$ \quad
Lily Goli$^{2,3}$ \quad
Andrea Tagliasacchi$^{1,2,3}$ \quad
Niloy J. Mitra$^{4}$
\\[0.25cm]
\normalfont\normalsize
$^{1}$Simon Fraser University \quad
$^{2}$Wayve Labs \quad
$^{3}$University of Toronto \quad
$^{4}$University College London}

\begin{document}
\maketitle
\begin{abstract}
Embodied search in unknown environments requires agents to reason about where a target is likely to be under partial observability and limited resources.
Vision-language models (VLMs) supply this reasoning zero-shot, yet each decision incurs a model call whose cost grows with the evidence the agent must retain across searches.
We introduce \methodname, a search agent whose persistent scene memory serves as both its long-term memory and its interface to the VLM.
The VLM reasons over a compact view of this memory, retrieves details on demand, and composes high-level actions into plans, so it also decides when it is next consulted.
Across four VLMs on GOAT-Bench, \methodname attains the highest success at near-minimal token cost; on a 20$\times$ cheaper VLM, it still surpasses prior zero-shot agents running on the expensive one.
On HM3D-OVON, it outperforms the strongest trained policy on unseen categories.
Effective and efficient VLM-based search thus depends not only on semantic reasoning, but also on how an agent represents and exposes its evidence.
\end{abstract}

\section{Introduction}

Agents built on general-purpose vision-language models (VLMs)~\cite{Rana23,Ziliotto25,Wang26,ZhouJ26,AnthropicRobotics,AnthropicFable} can now perform, zero-shot, many robotic tasks that once required specialist models~\cite{Chaplot20,Wijmans20,Zhu25}.
Object search is a clear example: drawing on what VLMs know about where objects usually are, agents find whatever object a person names in homes they have never seen~\cite{Gadre23,Yokoyama24,Yang25,Huang26}.
The main concern for these agents, besides their speed, is their \textit{cost}.
Such an agent is the software that runs the robot and calls the VLM whenever it needs a decision; each call is paid for by the token, in money in the cloud or in compute on the robot.
Unlike reactive control such as obstacle avoidance, search does not need split-second responses and can benefit from chains of reasoning, but their cost remains a bottleneck.

The cost grows further when the agent must remember.
A robot searching for one object after another during the day must remember where it has already looked, but a VLM does not remember past calls on its own.
As in a chat, where each message resends the whole conversation, the agent must resend everything the VLM should know with each call, as its \textit{context}.
The VLM reads, and is billed for, the whole context at every call.
Cost thus comes down to two numbers: how often the agent calls the VLM, and how large each context is.

\begin{figure}[t]
    \centering
    {\fontsize{9}{10.8}\selectfont\itshape ``Could you find \rule[-.15ex]{2.5em}{.4pt}\,?''}\\[4pt]
    \raisebox{-0.006\linewidth}[0.3769\linewidth][0pt]{\input{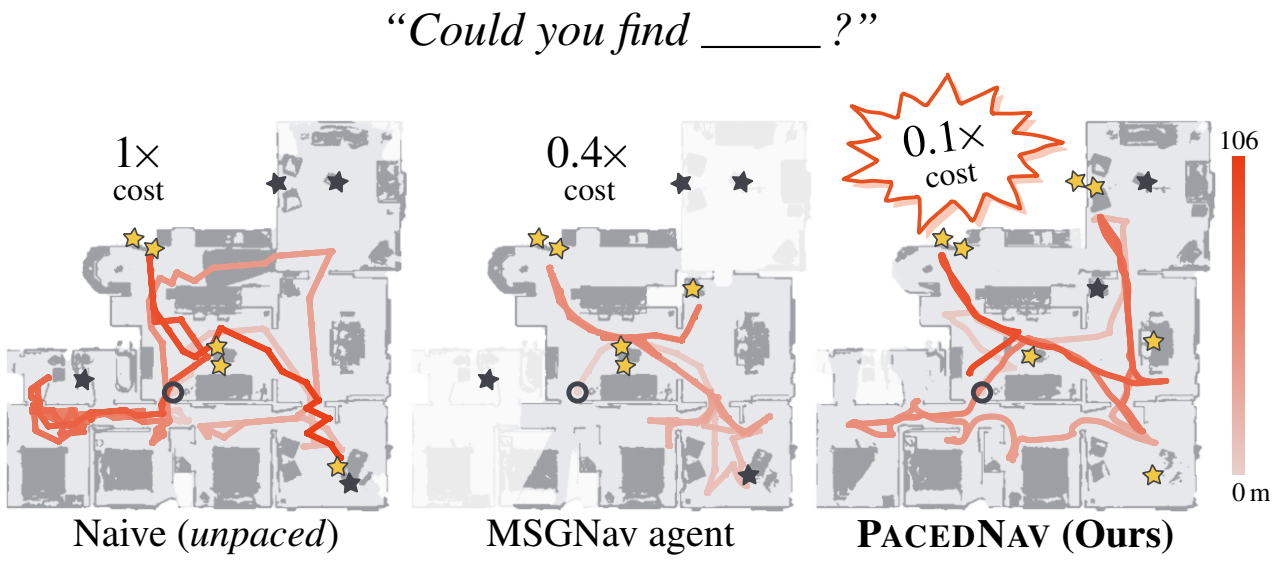}}
    \vspace{-3pt}%
    \captionof{figure}{%
    One GOAT-Bench~\cite{Khanna24} episode of nine search tasks, played by each agent with the same VLM (gpt-6.1-sol).
    The \unpaced agent and MSGNav~\cite{Huang26} both solve 5 tasks, while the proposed \methodname solves 7.
    Each map shows what the agent explored over a faint house plan, its path fading in from the start~(\startring) and its meters walked~(scale at right). 
    Stars mark each task's goal, gold~(\goalstar{medalgold}) where the agent found it and ink~(\goalstar{goalink}) at the instance nearest the start where it missed.
    Numbers give the token cost in this episode relative to the \unpaced agent's best case (see~\cref{tab:costs} for dataset means).
    }
    \label{fig:\currfilebase}
\end{figure}

The two commonly used approaches to remember each inflate these numbers.
The first keeps everything in the context: the agent calls the VLM after every motion and resends all it has seen so far~\cite{Yao23,Goetting25}.
The hundredth call then rereads the ninety-nine steps before it, so the tokens billed over a search grow with the square of its length.
Prompt caching discounts rereading an unchanged start of the context, but only for minutes to hours~\cite{OpenAICache,AnthropicCache}, while a robot's day spans much longer.
With a capable VLM, such an agent succeeds but at a high token cost, and with a cheaper VLM its success collapses from 73.7\% to 13.3\%~(\cref{tab:costs}). 
The second clears the context after each task, which keeps calls small but forgets what was explored, so the robot searches the same rooms again, paying twice in tokens and in search time.

We take a different approach and present \methodname, a training-free search agent that keeps its memory \textit{outside} the VLM and shows the VLM only a compact summary, much as an operating system pages memory into a limited workspace~\cite{Packer23}.
The agent stores what the robot observes in a \textit{scene memory}: its camera frames, a spatial map, and a hierarchical scene graph, consisting of rooms, regions, and objects.
At each call, the VLM reads only a top-down map image and a (textual) list of rooms, and asks for details when it needs them, such as an earlier frame of a fridge to check for the ketchup; thus, the agent, by deciding when and what to read, \textit{paces} itself. 
Because the scene memory persists, each task starts with a fresh, short context without forgetting what earlier tasks explored.
To call the VLM less often, we let it choose high-level tools~\cite{Schick23}, such as walking to a room or writing a note, that the agent carries out with its own code.
The VLM can chain several tools into one plan, such as walking to the kitchen and then looking at the fridge, and is called again only once the plan has run, so it sets the pace of its own calls~(\cref{fig:overview}).
In contrast, prior agents ask the VLM for each next action~\cite{Chen26,Wang26} or call it at fixed, less frequent points~\cite{Zhu26,Xiong26}, whereas the concurrent NavHarness~\cite{ZhaoX26} also lets the VLM pace itself.

We evaluate \methodname on searches for several objects in a row in GOAT-Bench~\cite{Khanna24}, and for single objects in HM3D-OVON~\cite{Yokoyama24ovon}.
Across four VLMs whose prices per token span a 250$\times$ range, \methodname reaches the highest success with every VLM while spending the fewest or nearly the fewest tokens~(\cref{tab:costs}).
With a VLM that is 20$\times$ cheaper per token, it succeeds more often than prior zero-shot agents~\cite{Huang26,Yang25} running on the more expensive VLM~(68.6\% \vs 67.1\%).
With a capable VLM, its context peaks at about 14k tokens per episode on average, below the 21--23k per task of NavHarness~\cite{ZhaoX26}.
On HM3D-OVON, it succeeds more often on unseen categories than the strongest policy trained on the benchmark~\cite{Zhu25}~(49.2\% \vs 40.8\%).
Our findings show that, for search, by pacing what a VLM reads and how often it is asked matter as much as which VLM is asked, and deserve careful design.

\begin{figure}[t]
\centering
\setlength{\unitlength}{\linewidth}%
\begin{picture}(1,0.6983)%
\put(0,0){\includegraphics[width=\linewidth]{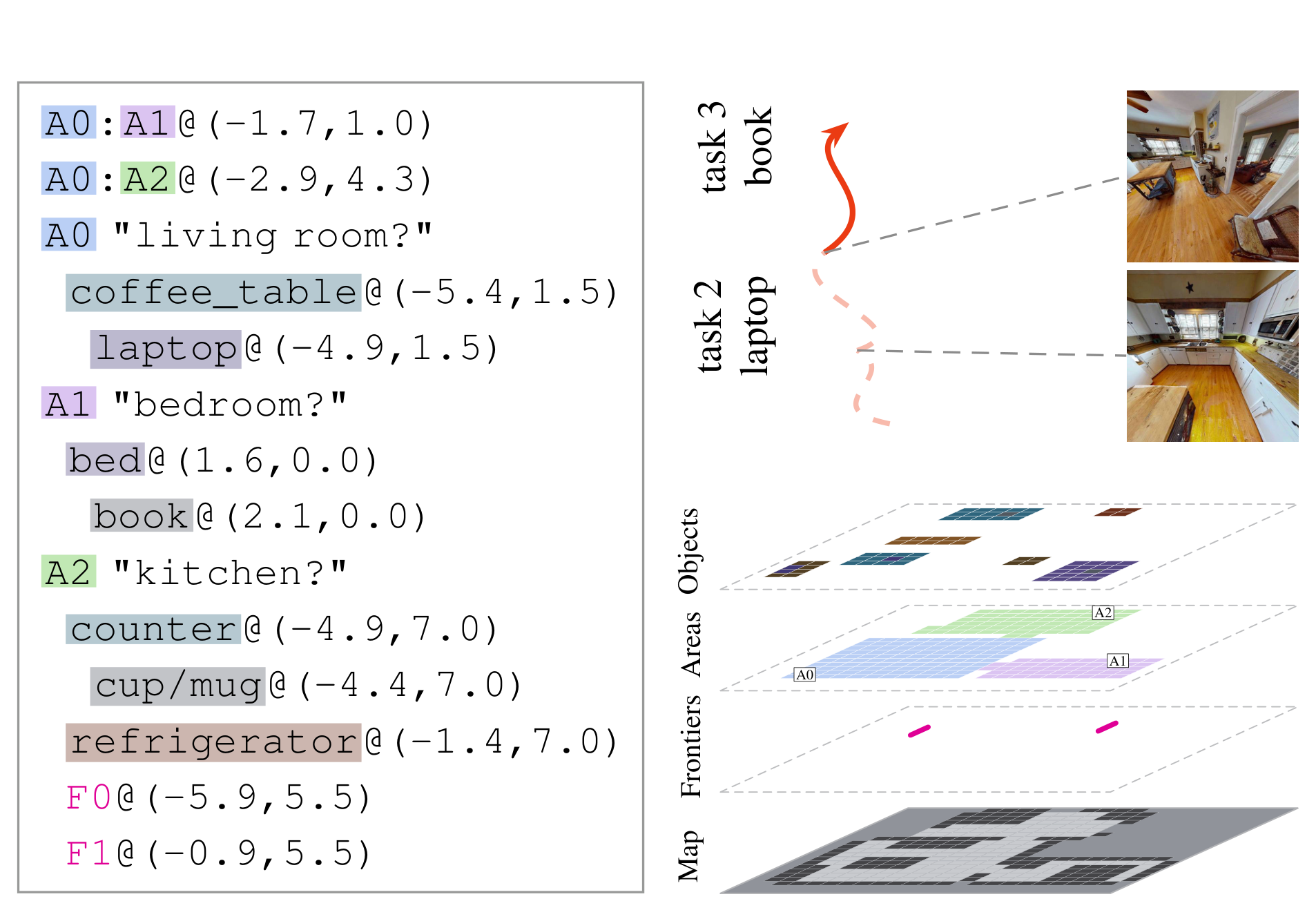}}%
\put(0.0152,0.6626){\makebox(0,0)[bl]{\footnotesize Scene graph~(text view)}}%
\put(0.5100,0.6626){\makebox(0,0)[bl]{\footnotesize Frames and trajectory}}%
\put(0.5110,0.3426){\makebox(0,0)[bl]{\footnotesize Spatial map}}%
\end{picture}
\caption{%
\textbf{Persistent scene memory~--} The agent retains posed camera frames~(top right), a spatial map~(bottom right), and a hierarchical scene graph~(left) across requests.
Dashed trajectory segments show earlier searches, and the solid segment shows the current search for the book.
The graph uses the text-view syntax, with area links, coordinates, and indentation for support relations.
Text highlights give each area and object its color in the spatial map, and frontiers appear in magenta.
}
\label{fig:\currfilebase}
\end{figure}
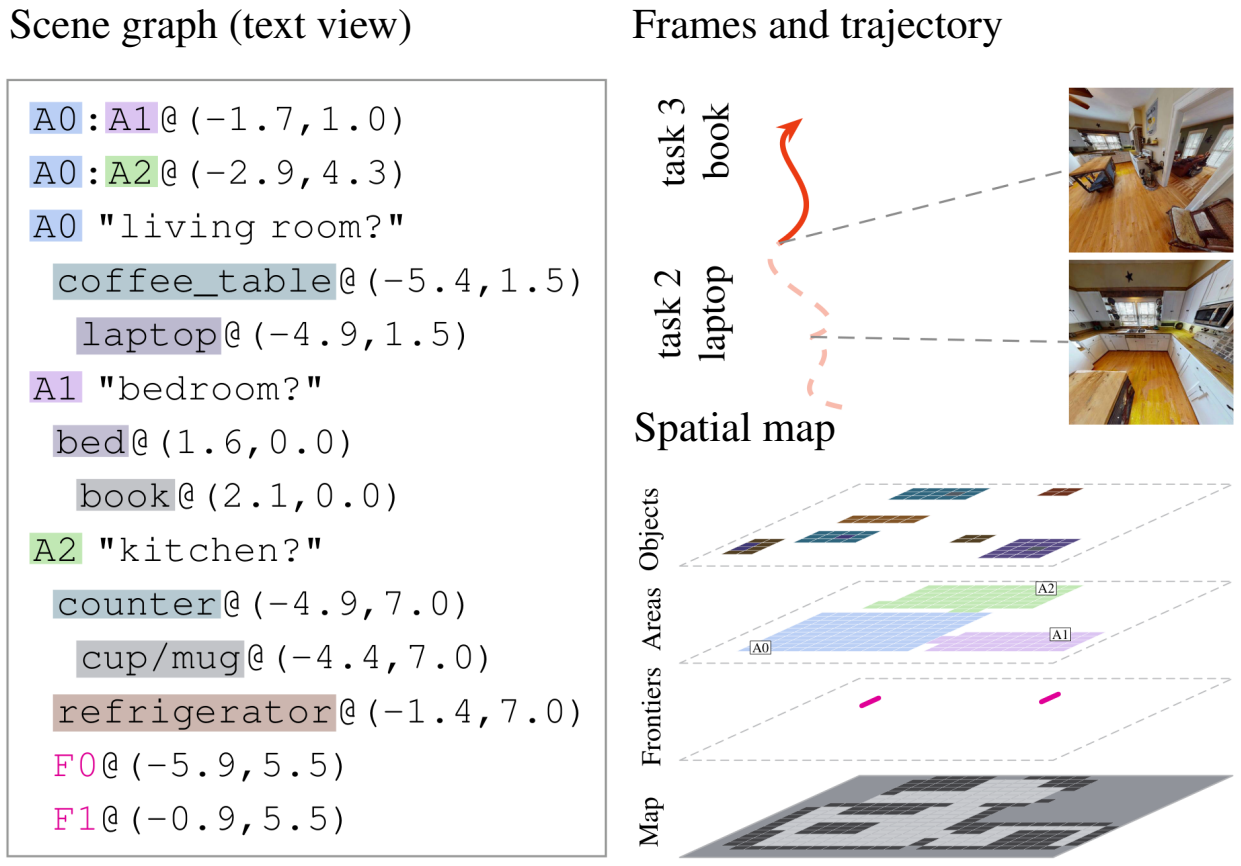

\section{Related works}
\label{sec:related}

Frontier-based~\cite{Yamauchi97} and next-best-view methods~\cite{Gonzalez02,Cao21,Bourgault02,Yan23,Jiang24} choose where to look next by coverage or by the information a view is expected to reveal.
We instead search, using VLMs, for an open-vocabulary target under budgets of robot actions and model calls.

\paragraph{Learned navigation policies.}
Learned policies move the cost of reasoning into training, and run the trained model at each later decision. 
They learn from reinforcement~\cite{Wijmans20,WangS26} or from trajectories~\cite{Zhu25,Xue26}. 
Navigation foundation models train one policy for several tasks~\cite{ZhangJ25,Zhang26}. 
Like modular policies~\cite{Chaplot20}, our agent builds its map with local perception. 
It leaves decisions to a VLM that we do not fine-tune, so we instead make its model calls fewer and hence cost cheaper.

\paragraph{Scene graphs.}
Scene graphs compactly represent an environment as entities and their relations, built from RGB-D observations~\cite{Werby24}, often incrementally~\cite{Wu21,Hughes22,Gu24}.
LLMs plan over them to ground plans, select (exploration) frontiers (i.e., boundaries between explored and unexplored space), or match goals~\cite{Rana23,Yin24,Yin25}.
Our textual list is a hierarchical scene graph that writes only its top edges, and the model reads the rest on demand.

\paragraph{Foundation-model agents.}
LLMs and VLMs bring priors about where objects are likely to be, which guide frontier selection~\cite{Yokoyama24,Jiang25,Ashton25}.
Training-free agents compose navigation primitives~\cite{Ziliotto25} or call a VLM at points that their pipelines set~\cite{Yang25,Huang26}.
Others expose robot capabilities as tools that the model calls in a loop~\cite{Chen26,Wang26}, or call the model less often to save tokens~\cite{Zhu26,Xiong26}.
\citet{ZhouJ26} let the model choose every robot action and report its cost on vision-and-language navigation, not object search.
Concurrent with our work, NavHarness~\cite{ZhaoX26} keeps memory across the tasks of lifelong navigation and projects its cost over a long deployment.
To the best of our knowledge, no method for lifelong multi-modal search apart from the concurrent work NavHarness both lets the model set when it is called and lowers the cost of these calls.
Our agent does both, with a compact working memory that keeps each call small.

\section{Method}
\label{sec:method}

We search an initially \textit{unexplored}, \textit{static} indoor environment for objects requested \ul{one at a time}~(\SupplementaryMaterial{}).
An \textit{episode} contains multiple requests in the same environment, each defining one search task.
A request names an object category, such as a mug, or specifies a particular instance through a description or a reference image.
After each search, the robot receives the next request and continues from its current position, retaining what it has observed.
The content of future requests and the number of tasks remain \ul{unknown} to the robot.
It receives egocentric color and depth observations and moves through discrete forward steps and turns.
We assume known poses, supplied by the simulator's position and compass sensors in our experiments.
We end each search when it exhausts its robot-action or model-call budget~(\SupplementaryMaterial{}).
To complete a task, the agent must stop near the requested object under the benchmark's success criterion~(\cref{sec:experiments}).

\begin{figure}[t]
\centering
\includegraphics[width=\linewidth]{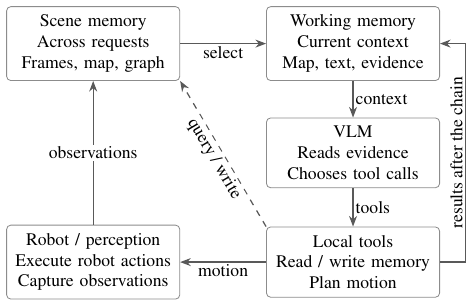}
\captionof{figure}{%
\textbf{Memory and tools set the pace of search~--} The agent retains observations in scene memory and selects image and text evidence for the VLM's working memory.
The VLM chooses a chain of tool calls, which local routines execute before returning results.
Tools retrieve stored evidence or move the robot to gather new observations, which update scene memory for the current and later requests.
Tool execution requires no additional VLM inference, while selecting calls and reading results consume tokens.
}
\label{fig:\currfilebase}
\end{figure}

\subsection{Searching with memory and tools}
Our core idea is to keep what the robot observes outside the VLM, and let the VLM choose both what evidence to read and how much to do before reading again.
In \methodname, \textit{scene memory} stores observations and spatial relations outside the VLM across tasks, while \textit{working memory} is the selected information in its current context~(\cref{fig:overview}).
The VLM retrieves evidence from scene memory through \textit{tools}, locally implemented functions.
It can chain tool calls before reading their results, so one model call can cover many low-level robot \textit{actions}, such as forward steps and turns.
We use pretrained perception~\cite{Cheng24,Kirillov23} and a pretrained VLM without fine-tuning either for search.

\subsection{Scene memory}
\label{sec:memory}
To reuse observations across searches, \methodname maintains three forms of scene memory: \begin{enumerate*}[label=(\roman*), itemjoin={{, }}, itemjoin*={{, and }}] \item archived camera frames \item a spatial map \item a hierarchical scene graph \end{enumerate*}~(\cref{fig:memory_onecol}).
We express locations as points with coordinates $(x,y)$ in meters, in one frame \textit{shared} by all tasks of an episode.
The origin is the robot's starting position.
An opening sweep captures the surroundings, from which we estimate the dominant wall orientation and align the map axes.
We update these representations locally as the robot moves, using pretrained perception to associate object candidates across frames before linking them to the map and graph.

To build this shared set of candidates, we follow MSGNav~\cite{Huang26} and detect objects with YOLO-World~\cite{Cheng24}, segment them with the Segment Anything Model~(SAM)~\cite{Kirillov23}, and associate detections across views in 3D.
We retain the associated observations and name each object by its most frequent detected category.
Association does not require identical masks across views, although inconsistent detections can still split or merge objects incorrectly.
The detector searches a fixed vocabulary of common indoor objects, extended by the current category goal and additional object names requested by the VLM.
These additions persist across tasks.
If an object also receives an added name, we show that name beside its category, as in \texttt{cup/mug}.
These names identify candidates to inspect against the request.
Perception runs automatically on captured frames, without a VLM call.

\paragraph{Archived camera frames.}
To check an object's appearance later, we archive captured RGB frames on disk, indexed by capture number and linked to their camera poses and object observations.
During a walk, we capture at intervals of distance and rotation, skipping routes already surveyed for the current detector vocabulary.
A new name makes these routes eligible for capture again~(\SupplementaryMaterial{}).
All captured frames stay in scene memory until the VLM requests them, rather than entering its context as they are captured.%

\paragraph{Spatial map.}
To distinguish where the robot has looked from where it can explore next, we project depth observations into a top-down occupancy grid.
We record observed floor, walls, and obstacles, and leave unobserved space unknown.
We group floor cells bordering unknown space into \textit{frontiers}, named \texttt{F0}, \texttt{F1}, and so on.
To organize the explored floor into room-sized regions, we apply Voronoi-based room segmentation~\cite{Bormann16} and name the resulting \textit{areas} \texttt{A0}, \texttt{A1}, and so on.
We update areas and frontiers as the map grows~(\SupplementaryMaterial{}).
Where two areas touch, we record a \textit{link}, such as \texttt{A0:A1}, with a point on their shared boundary.
An area records geometry, while a room label such as kitchen is a hypothesis that the VLM can add later.

\paragraph{Hierarchical scene graph.}
To retrieve objects by place and by what supports them, we arrange areas, frontiers, and objects in a scene graph.
We infer support from the relative heights and footprint overlap of observed 3D boxes.
The hierarchy retains relations that a top-down map can obscure.
We give each area, frontier, and object a representative point on its observed cells.
To distinguish object instances, we combine the category with this point, as in \texttt{mug@(1.8,-2.6)}.
The same references name targets in the map, text, and tool calls.

\subsection{Compact working memory}
\label{sec:working}

\begin{figure}[t]
    \centering
    \setlength{\unitlength}{\linewidth}%
    \begin{picture}(1,0.5535)%
    \put(0,0){\includegraphics[width=\linewidth]{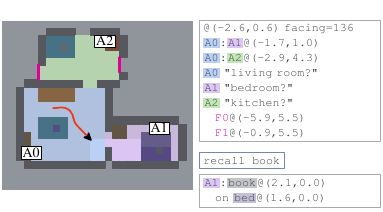}}%
    \put(0.0072,0.5222){\makebox(0,0)[bl]{\footnotesize Semantic map~(image)}}%
    \put(0.5202,0.5222){\makebox(0,0)[bl]{\footnotesize Scene graph~(text)}}%
    \end{picture}
    \captionof{figure}{
    \textbf{Working memory~--} At each call, the working memory gives the model the task, the semantic map, stored as an image, and the top levels of the hierarchical scene graph, stored as text, which we call the text map.
    Tool \texttt{recall} queries the scene graph locally and returns selected entries as text.
    Text highlights give each area and object its color in the image, and frontiers appear in magenta.
    }
    \label{fig:\currfilebase}
\end{figure}

To keep calls small, we render scene memory as an image and a short text listing, then retrieve further evidence on demand~(\cref{fig:working_memory}).
We call the image the \textit{semantic map}, a rendering of the spatial map with object categories, colored areas, frontiers, and the robot's pose and trajectory.
Each object takes the color of its functional class, such as seating or storage, or a neutral color otherwise.
Objects that the VLM requested are highlighted.
We resend the image \ul{only} when it changes, and otherwise report that the map is unchanged.
Beside it, the \textit{text map} lists the robot's pose, links between areas, and each area with its frontiers indented beneath it.
Area labels and notes accompany the corresponding entries.
This text gives the VLM explicit references for the places it sees on the image.

\paragraph{Memory retrieval tools.}
To avoid listing every object at every call, the \texttt{recall} tool searches the scene graph locally and returns the requested entries as text.
The VLM can request the contents of an area, objects near a point, all instances of a category, or what an object supports and rests on.
For example, \texttt{recall} returns the book on the bed in \Cref{fig:memory_onecol} as one line of text.
To decide whether a candidate matches an image or description goal, the VLM can request its archived frame through the \texttt{reveal} tool.
Thus, the default working memory shows where to search, while retrieved text and images supply the evidence for a particular decision.

\paragraph{Cross-task notes.}
\label{sec:context}
To keep earlier searches from accumulating in every later context, we start a fresh conversation for each task.
Before switching tasks, we ask the VLM for a short \textit{task note} about the search, such as the areas checked and dead ends encountered.
The next conversation opens with the new request, this note, and an automatically generated inventory of observed objects grouped by area.
We compress repeated categories to counts while retaining individual references for objects with notes.
The map, archived frames, detector vocabulary, and notes remain in scene memory and are available to the new task.
When a task approaches the model's context limit, we ask the VLM to compress it.
We replace older exchanges with this summary, retain recent rounds, and add the object inventory again.
The context can therefore grow within a task, but it need not carry the full history of the episode.

\begin{figure*}[t]
    \centering
    \input{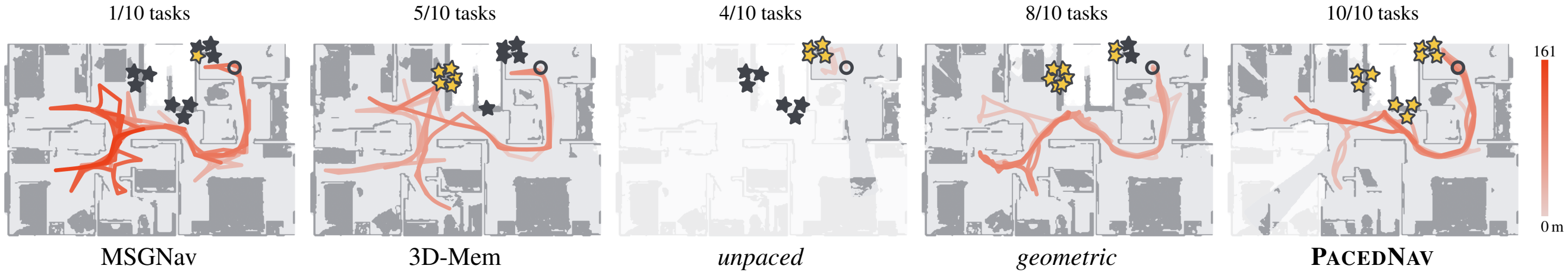}\\[1pt]
    \captionof{figure}{%
    \textbf{Direct paths with scene memory~--} One GOAT-Bench episode with the cheaper VLM~(gpt-6-luna).
    The episode consists of ten tasks that switch between \ul{handrail}~(two instances) and \ul{hanging clothes}.
    MSGNav~\cite{Huang26} exhausts its budget of robot actions in seven of the ten tasks.
    3D-Mem~\cite{Yang25} finds the handrail but never the clothes, although they are placed near the start.
    The \unpaced agent stops exploring early and solves four tasks, all for the target near the start.
    The \baseline agent, whose map keeps no objects, solves eight tasks: it reaches the hanging clothes twice, then stops 11\,m from them in two later tasks.
    \methodname explores in the first task, then goes straight back and forth between targets while the others wander.
    Each map shows what the method explored over a faint plan of the house, its path fading in from the start~(\startring) with the meters walked~(scale at right).
    Stars mark each task's goal, gold~(\goalstar{medalgold}) where the agent found it and ink~(\goalstar{goalink}) at the instance nearest the start where it missed.
    Above each map are the tasks solved.
    The \SupplementaryMaterial{} details how \methodname reasons and acts in this episode.
}
    \label{fig:\currfilebase}
\end{figure*}

\subsection{Tools and pacing}
\label{sec:tools}

To let one decision cover many robot actions, we expose high-level tools with typed arguments.
The VLM selects the arguments, and local routines execute the calls and return concise results.
Execution requires no additional VLM inference, but the call arguments and returned text or images consume tokens when the VLM reads them.
Only \texttt{move} and \texttt{finish} issue robot actions.
The other tools retrieve evidence, measure routes, or write memory without moving the robot.
The \SupplementaryMaterial{} summarizes the tool interface.

\paragraph{Moving tools.}
To act on a search decision, \texttt{move} plans and follows a route to an object, area, frontier, link, or point, or turns the robot in place.
We plan around observed obstacles and allow routes through space whose occupancy is still unknown.
Captures along the route update the scene memory, and local navigation policy handles obstacles encountered on the way.
To compare destinations before moving, \texttt{path} reports route lengths and the links crossed, since straight-line distance can cross walls.
When the VLM has chosen an answer, \texttt{finish} ends the task.
If the answer names an object, we first walk the robot up to it before stopping.
For a point or area answer, we stop the robot where it stands.
We evaluate success from the stopping position.

\paragraph{Revealing a frame.}
To inspect a candidate without another trip, \texttt{reveal} retrieves an archived frame for each requested target.
We favor large detected image boxes for objects and centered views with depth coverage for places.
The VLM can also request a frame by camera pose~(\SupplementaryMaterial{}).
Revealed frames enter the conversation and remain until the task ends or a summary replaces the older exchanges.
To search for objects beyond the detector's current vocabulary, \texttt{detect} adds names for subsequent captures to search.

\paragraph{Keeping additional notes.}
To preserve what it infers from the evidence, the VLM writes short notes through \texttt{note}.
A note can label an area as a likely kitchen, describe a candidate's appearance, or record a place worth revisiting.
We attach notes to areas, objects, frontiers, or points and return them with the corresponding memory entries.
These notes persist across tasks, while each new request determines which observed objects are relevant.

\paragraph{Chaining tools.}
To set the pace of its calls, the VLM can chain several tools in one reply~(\cref{fig:overview}).
We execute the calls in order, each against the state left by the preceding call, and let the VLM read their results only after the chain returns.
For example, the VLM can compare several candidates with \texttt{recall}, \texttt{path}, or \texttt{reveal} in one reply before committing to a move.
Once it commits, one reply can \texttt{move} to the target and \texttt{reveal} its captured frame, and the next call reads the frame and decides whether to \texttt{finish}.
If a tool cannot run, it returns the reason.
The VLM thus chooses how far to commit before it needs feedback, while local routines carry out the intervening sensing and motion.

\section{Experiments}
\label{sec:experiments}

On the GOAT-Bench~\cite{Khanna24}, where a robot searches for one object after another in the same house, we compare the success and cost of \methodname with other zero-shot methods across four VLMs whose prices span a 250$\times$ range~(\cref{sec:goat}).
On HM3D-OVON~\cite{Yokoyama24ovon}, we compare \methodname with methods trained on the benchmark, on both seen and unseen object categories~(\cref{sec:ovon}).
Finally, we remove its parts one at a time to measure what each contributes~(\cref{sec:ablations}).

\subsection{Experimental setup}
\label{sec:setup}

\paragraph{Benchmarks.}
Both benchmarks place the robot in 3D scans of real houses from Habitat-Matterport 3D~(HM3D)~\cite{Ramakrishnan21}, simulated in Habitat~\cite{Savva19}.
GOAT-Bench~\cite{Khanna24} tests lifelong search: each episode makes 5--10 requests in one house, as in~\Cref{sec:method}, each naming an object by its category, a description, or an image.
We use its test set~(val\_unseen): 360 episodes in 36 houses not used for training, requesting only categories absent from training.
HM3D-OVON~\cite{Yokoyama24ovon} asks for a single object category per episode.
Its test episodes~(the val splits) form three groups by how the requested category relates to those that trained methods learn from: the same categories, their synonyms, or unseen ones.
We use the 360 test episodes that MTU3D~\cite{Zhu25} samples, 120 per group.

\paragraph{VLMs.}
We run four VLMs, which we call the flagship~(gpt-6-astra), capable~(gpt-6.1-sol), cheaper~(gpt-6-luna), and open-weight VLM~(qwen3.8-27b); the last one can also run locally.
Their input tokens cost 100$\times$, 20$\times$, 1$\times$, and 0.4$\times$ those of gpt-6-luna.
We always compare the methods that we run with the same VLM, and use the capable VLM (gpt-6.1-sol) on HM3D-OVON.

\paragraph{Baselines.}
On GOAT-Bench, we compare with two zero-shot methods that also give a VLM a scene memory: MSGNav~\cite{Huang26} keeps a 3D scene graph of named objects with images, and 3D-Mem~\cite{Yang25} keeps \textit{memory snapshots}, images that each show a cluster of objects.
Both use our object detector and, with the capable VLM, succeed about as often as their papers report with the older gpt-4o~\cite{Huang26,Yang25}.
The concurrent NavHarness~\cite{ZhaoX26} moves the robot differently and estimates its position with simultaneous localization and mapping~(SLAM), so we compare with its reported results separately, on all 360 episodes.
For cost, we also run the trained MemoryExplorer~\cite{WangS26}, a Qwen2.5-VL fine-tuned with reinforcement learning, locally.

On HM3D-OVON, we take the results that MTU3D~\cite{Zhu25} reports for itself and others, mostly \textit{trained policies}, networks trained on the benchmark's training houses to choose robot actions.
The others are Uni-NaVid~\cite{ZhangJ25}, a VLM trained to output actions, the zero-shot VLFM~\cite{Yokoyama24}, which heads to the frontier a VLM finds most relevant, and TANGO~\cite{Ziliotto25}, which has a language model compose pretrained navigation routines.
We also include the reported NavFoM~\cite{Zhang26}, a general navigation model not trained on HM3D-OVON.

\paragraph{Reduced variants of \methodname.}
We also build two baselines by removing parts of \methodname.
The \unpaced shows the VLM only the current camera image after every short move~(a turn and at most 1\,m forward) and keeps the episode in one conversation, so it has no scene memory, tool chaining, or fresh context per task~(\cref{sec:context}).
The \baseline keeps only a depth-based map of free and blocked space~(\cref{sec:memory}), without objects, areas, \texttt{recall}, \texttt{detect}, or \texttt{note}, so it moves only to frontiers and points.
Since running every method on all 360 GOAT-Bench episodes is costly, we compare all methods on 36 episodes, one per house, and run \methodname and \baseline on all 360.

\begin{table}[t]
\centering
\footnotesize
\setlength{\tabcolsep}{5pt}
\resizebox{\linewidth}{!}{%
\begin{tabular}{@{}lrrrrrr@{}}
 & \multicolumn{2}{c}{success} & \multicolumn{3}{c}{cost} & \multicolumn{1}{c}{motion} \\
\cmidrule(lr){2-3} \cmidrule(lr){4-6} \cmidrule(l){7-7}
Method & SR$\uparrow$ & SPL$\uparrow$ & base$\downarrow$ & total tok.$\downarrow$ & tok./tsk$\downarrow$ & actn./tsk$\downarrow$ \\
\midrule
\multicolumn{7}{@{}l}{\textit{qwen2.5-VL}$^1$} \\
MemoryExplorer & 42.7 & 24.6 & -- & 2.6M & 10k & 188 \\
\midrule
\multicolumn{7}{@{}l}{\textit{qwen3.8-27b}$^2$} \\
MSGNav & 51.4 & 33.9 & 0.4$\times$ & 110.8M & 435k & 173 \\
3D-Mem & 60.8 & 42.2 & 0.4$\times$ & 29.8M & 117k & 80 \\
\textbf{\methodname} & \underline{64.7} & \underline{42.9} & 0.4$\times$ & \underline{25.3M} & \underline{99k} & 100 \\
\baseline & 50.2 & 26.9 & 0.4$\times$ & 57.3M & 225k & 173 \\
\midrule
\multicolumn{7}{@{}l}{\textit{gpt-6-luna}} \\
MSGNav & 49.4 & 29.7 & 1$\times$ & 19.1M & 75k & 190 \\
3D-Mem & 60.4 & 41.9 & 1$\times$ & \underline{5.1M} & \underline{20k} & 94 \\
\textbf{\methodname} & \underline{68.6} & \underline{46.5} & 1$\times$ & \underline{5.1M} & \underline{20k} & 82 \\
\baseline & 56.9 & 25.8 & 1$\times$ & 13.2M & 52k & 150 \\
\unpaced & 13.3 & 9.9 & 1$\times$ & 4.8--9.1M\rlap{*} & 19--36k\rlap{*} & 20 \\
\midrule
\multicolumn{7}{@{}l}{\textit{gpt-6.1-sol}} \\
3D-Mem & 66.7 & 43.6 & 20$\times$ & 9.0M & 35k & 133 \\
MSGNav & 67.1 & 45.4 & 20$\times$ & 18.5M & 73k & 190 \\
\textbf{\methodname} & \first{\underline{82.4}} & \second{\underline{56.2}} & 20$\times$ & \underline{3.5M} & \underline{14k} & 88 \\
\baseline & \third{77.6} & 44.4 & 20$\times$ & 3.9M & 15k & 118 \\
\unpaced & 73.7 & \third{53.6} & 20$\times$ & 23.4--36.9M\rlap{*} & 92--145k\rlap{*} & 66 \\
\midrule
\multicolumn{7}{@{}l}{\textit{gpt-6-astra}} \\
\textbf{\methodname} & \first{\underline{82.4}} & \first{\underline{57.7}} & 100$\times$ & 3.6M & 14k & 92 \\
\baseline & \second{78.4} & 48.3 & 100$\times$ & \underline{3.3M} & \underline{13k} & 108
\end{tabular}
}

\captionof{table}{\textbf{Success and cost on GOAT-Bench~--}
36 GOAT-Bench test episodes, one per house.
SR and SPL in \%.
Base is the price of an uncached input token relative to gpt-6-luna, and tok. weighs each token by its price~(\SupplementaryMaterial{}).
\medalkey
The best success and cost within each VLM are \underline{underlined}.
{\footnotesize
* \unpaced keeps one conversation per episode, so its cost depends on the cache.
Its costs run from the best case, with the prefix caching through the episode, to the worst case, with the cache expired before each task~(\cref{sec:context}).
$^1$ MemoryExplorer runs its authors' weights locally, with no price and no cache, so tok.\ counts every token once.
$^2$ Qwen3.8 27B has open weights and can run locally.
Its base is the input price of the cheapest cloud deployment provider.
}}
\label{tab:\currfilebase}
\end{table}

\paragraph{Control setting.}
On GOAT-Bench, every method that we run controls the same simulated Stretch robot~\cite{Kemp22} with the camera placement of 3D-Mem~\cite{Yang25}, perceives depth up to 5\,m, and takes at most 500 robot actions per task.
A task succeeds if the robot ends within 1\,m of the goal, as in 3D-Mem.
On HM3D-OVON, we follow the benchmark's robot and camera setup~(\cite{Yokoyama24ovon}, \SupplementaryMaterial{}) with at most 500 robot actions per episode, and, as in MTU3D, \methodname sees up to 3\,m.
An episode succeeds if the robot stops within 0.25\,m of a position from which the requested category is visible.

\paragraph{Metrics.}
We report the \textit{\ul{success rate}}~(SR), the share of tasks or episodes that succeed.
A GOAT-Bench episode succeeds if all of its tasks do.
The \textit{\ul{success weighted by path length}}~(SPL)~\cite{Anderson18} also rewards shorter paths.
For cost, we count \textit{\ul{token-equivalents}}~(tok.), which weigh each token by its price relative to an uncached input token of the same VLM.
Token-equivalents are totals and per-task means in \Cref{tab:costs}, and per-episode means in the ablations.
The \textit{\ul{peak context}} is the largest prompt, in tokens, that a single VLM call reads in an episode, averaged over episodes.
For motion, we report \textit{\ul{robot actions}} per task~(\SupplementaryMaterial{}).

\subsection{Lifelong search on GOAT-Bench}
\label{sec:goat}

\paragraph{Analysis of \Cref{tab:costs}} shows three things: \begin{enumerate*}[label=(\roman*), itemjoin={{, }}, itemjoin*={{, and }}] \item the agent around the VLM matters as much as the VLM itself \item a capable VLM can succeed without a scene memory, but at a much higher cost \item \methodname takes shorter paths \end{enumerate*}.

First, with the cheaper VLM, \methodname succeeds more often~(68.6\%) than MSGNav and 3D-Mem do with the 20$\times$ more expensive capable VLM~(67.1\% and 66.7\%).
With every VLM, \methodname has the highest SR and SPL at nearly the fewest token-equivalents.
With the capable VLM, it succeeds about 15 points more often than MSGNav and 3D-Mem, which spend 5.4$\times$ and 2.6$\times$ its token-equivalents.
Only \baseline with the flagship VLM, by 6\%, and \unpaced with the cheaper VLM, while its cache persists, spend fewer, and both succeed less often.

Second, the capable VLM succeeds even without a scene memory: \unpaced reaches 73.7\% with it, more than MSGNav and 3D-Mem, but only 13.3\% with the cheaper VLM.
It pays in cost, with 6.8$\times$ the token-equivalents of \methodname if the provider caches its growing conversation through the episode, and 10.7$\times$ if the cache expires before each task.

Third, \methodname takes shorter paths, with fewer robot actions than MSGNav and \baseline with every VLM.
The counts of MSGNav, taken from its recorded positions, are lower bounds~(\SupplementaryMaterial{}).
With the flagship and capable VLMs, the objects, areas, and tools that \baseline lacks raise SPL by 9.4 to 11.8 points, even where success is close.
\Cref{fig:trajectories} shows one episode with the cheaper VLM, in which \methodname goes straight between two targets while the other methods wander (\SupplementaryMaterial{}).

\paragraph{Analysis of~\Cref{tab:goat}}
shows that the results of \methodname above hold on all 360 episodes, and compares it with NavHarness, which reports results only on this full set.
Here, the objects, areas, and tools that \baseline lacks raise SR by 8.6 points with the cheaper VLM, and SPL by 8.8 with the capable VLM, whose SR barely changes.
With the capable VLM, the peak context of \methodname over a whole episode, 13.6k tokens on average, stays below the 20.7--23.2k tokens that NavHarness~\cite{ZhaoX26} reports for a single task~(\SupplementaryMaterial{}).
With the open-weight VLM, it succeeds in 62.3\% of the tasks, below the 71.7\% of NavHarness.
Part of the success of NavHarness comes from mechanisms that \methodname could adopt, such as checking the target in a clean context before stopping or a second attempt before giving up~\cite{ZhaoX26}.

\begin{table}[tb]
\centering
\footnotesize
\setlength{\tabcolsep}{5pt}
\begin{tabular*}{\linewidth}{@{\extracolsep{\fill}}llrrr@{\hspace{1.5ex}}}
 & & \multicolumn{2}{c}{per task} & \multicolumn{1}{c}{per episode} \\
\cmidrule(lr){3-4} \cmidrule(l){5-5}
VLM & Method & SR$\uparrow$ & SPL$\uparrow$ & SR$\uparrow$ \\
\midrule
\textit{qwen3.8-27b} 
 & NavHarness & \underline{71.7} & \third{\underline{48.2}} & \underline{14.4} \\
 & \textbf{\methodname} & 62.3 & 39.2 & 12.8 \\
\midrule
\textit{gpt-6-luna} & \textbf{\methodname} & \underline{65.7} & \underline{44.6} & \underline{17.8} \\
 & \baseline & 57.1 & 28.3 & 11.4 \\
\midrule
\textit{gpt-6.1-sol}* & \textbf{\methodname} & \second{\underline{79.8}} & \second{\underline{54.7}} & \third{31.4} \\
 & \baseline & \third{79.2} & 45.9 & \second{\underline{32.8}} \\
\midrule
\textit{gpt-6-astra} & NavHarness & \first{83.7} & \first{62.3} & \first{36.9}
\end{tabular*}

\captionof{table}{\textbf{Comparisons with NavHarness~--}
SR and SPL are in \%.
NavHarness is as reported on the whole test set~\cite{ZhaoX26}, with the simulator settings, cameras, and task filters of its own paper.
Per episode, SR is the share of episodes in which every task succeeds.
\medalkey
The best values within each VLM are \underline{underlined}.
{\footnotesize * Run through Codex, but through the OpenAI API in~\Cref{tab:costs}.}}
\label{tab:\currfilebase}
\end{table}

\subsection{Unseen object categories}
\label{sec:ovon}

\paragraph{Analysis of~\Cref{tab:ovon}}
shows that without any training, \methodname finds objects of never-seen categories as often as objects of seen ones.
Trained policies succeed less often on categories outside their training~\cite{Yokoyama24ovon,Zhu25}, while \methodname relies on a VLM that already knows where objects are likely to be~\cite{Yokoyama24,Ashton25}.
It has the highest SR on the synonym and unseen groups, and its SR varies by only 2.5 points across groups.
MTU3D succeeds more often on seen categories, at 55.0\% against 47.5\%, but drops to 40.8\% on unseen ones, where \methodname reaches 49.2\%.

\begin{table}[tb]
\centering
\footnotesize
\setlength{\tabcolsep}{5pt}
\resizebox{\linewidth}{!}{%
\begin{tabular}{@{}lrrrrrr@{}}
 & \multicolumn{2}{c}{seen} & \multicolumn{2}{c}{synonyms} & \multicolumn{2}{c}{unseen} \\
\cmidrule(lr){2-3} \cmidrule(lr){4-5} \cmidrule(lr){6-7}
Method & SR$\uparrow$ & SPL$\uparrow$ & SR$\uparrow$ & SPL$\uparrow$ & SR$\uparrow$ & SPL$\uparrow$ \\
\midrule
BC & 11.1 & 4.5 & 9.9 & 3.8 & 5.4 & 1.9 \\
DAgger & 18.1 & 9.4 & 15.0 & 7.4 & 10.2 & 4.7 \\
RL & 39.2 & 18.7 & 27.8 & 11.7 & 18.6 & 7.5 \\
BCRL & 20.2 & 8.2 & 15.2 & 5.3 & 8.0 & 2.8 \\
DAgRL & \third{41.3} & 21.2 & 29.4 & 14.4 & 18.3 & 7.9 \\
VLFM & 35.2 & 18.6 & 32.4 & 17.3 & 35.2 & 19.6 \\
Uni-NaVid & \third{41.3} & 21.1 & \third{43.9} & \third{21.8} & 39.5 & 19.8 \\
TANGO & -- & -- & -- & -- & 35.5 & 19.5 \\
DAgRL+OD & 38.5 & 21.1 & 39.0 & 21.4 & 37.1 & \third{19.9} \\
MTU3D & \first{55.0} & \second{23.6} & \second{45.0} & 14.7 & \third{40.8} & 12.1 \\
NavFoM & 37.7 & \first{25.5} & 43.3 & \first{29.9} & \second{43.6} & \first{31.3} \\
\midrule
\textbf{\methodname} (\textit{gpt-6.1-sol}) & \second{47.5} & \third{22.9} & \first{46.7} & \second{24.6} & \first{49.2} & \second{22.8} \\
\end{tabular}
}

\captionof{table}{\textbf{Object search in HM3D-OVON~--}
SR and SPL are in \%, and we score \methodname with the success criterion of the released HM3D-OVON code~\cite{Yokoyama24ovon}.
NavFoM is as reported by its own paper~\cite{Zhang26}, zero-shot with a single camera.
The other methods are as reported by MTU3D~\cite{Zhu25}.
\methodname runs with gpt-6.1-sol on the 360 episodes that MTU3D~\cite{Zhu25} samples, 120 per group.
\medalkey}
\label{tab:\currfilebase}
\end{table}

\subsection{Ablations}
\label{sec:ablations}

We remove the parts of \methodname one at a time, in the order of~\Cref{sec:method}, on the 36 GOAT-Bench episodes with the cheaper VLM unless stated otherwise.
With 36 episodes, the 95\% bootstrap interval of many changes includes zero, so we read them as trends.
The \SupplementaryMaterial{} gives details and further ablations.

\paragraph{Archived frames and detector vocabulary~--~\Cref{tab:abl_perception}.}
\texttt{reveal} shows the VLM archived camera frames, and the detector searches a fixed vocabulary of common indoor objects plus the names that \texttt{detect} adds~(\cref{sec:memory,sec:tools}).
Without \texttt{reveal}, the VLM never sees a camera image, and SR drops by 8.6 points: 11.4 on image, 9.1 on description, and 5.5 on category requests.
Without the fixed vocabulary, SR drops by 6.2 points.
Without \texttt{detect}, success drops by only 2.3 points overall, but by 6.5 on description requests.

\begin{table}[t]
\centering
\small
\setlength{\tabcolsep}{3pt}
\resizebox{\linewidth}{!}{%
\begin{tabular}{@{}lr@{\,}lr@{\,}lr@{\,}lr@{\,}lr@{}}
Method & \multicolumn{8}{c}{SR} & \multicolumn{1}{c}{frames} \\
\cmidrule(lr){2-9} \cmidrule(l){10-10}
& \multicolumn{2}{c}{overall$\uparrow$} & \multicolumn{2}{c}{object$\uparrow$} & \multicolumn{2}{c}{image$\uparrow$} & \multicolumn{2}{c}{description$\uparrow$} & \multicolumn{1}{c}{MB$\downarrow$} \\
\midrule
\textbf{\methodname} & 68.6 & & 72.2 & & 71.6 & & 61.0 & & 2.9 \\
$-$\texttt{reveal} & 60.0 & {\scriptsize\textcolor{gray}{$-$8.6}} & 66.7 & {\scriptsize\textcolor{gray}{$-$5.5}} & 60.2 & {\scriptsize\textcolor{gray}{$-$11.4}} & 51.9 & {\scriptsize\textcolor{gray}{$-$9.1}} & -- \\
$-$\texttt{detect} & 66.3 & {\scriptsize\textcolor{gray}{$-$2.3}} & 71.1 & {\scriptsize\textcolor{gray}{$-$1.1}} & 71.6 & & 54.5 & {\scriptsize\textcolor{gray}{$-$6.5}} & 2.4 \\
$-$fixed vocabulary & 62.4 & {\scriptsize\textcolor{gray}{$-$6.2}} & 64.4 & {\scriptsize\textcolor{gray}{$-$7.8}} & 63.6 & {\scriptsize\textcolor{gray}{$-$8.0}} & 58.4 & {\scriptsize\textcolor{gray}{$-$2.6}} & 3.7 \\
\end{tabular}
}
\captionof{table}{\textbf{Archived frames and detector vocabulary~--}
Removing \texttt{reveal}, \texttt{detect}, or the fixed vocabulary of the detector, with gpt-6-luna.
SR is in \%, overall and by goal type.
Frames gives the size of the archive of RGB frames that \texttt{reveal} reads.
Gray numbers give the change from \methodname.}
\label{tab:\currfilebase}
\end{table}

\paragraph{Semantic map and text map~--~\Cref{tab:abl_structure}.}
At each call, the working memory shows the VLM the semantic map as an image and the text map as text~(\cref{sec:working}), and both matter most for the weaker VLMs.
Removing the text map also removes the object inventory~(\cref{sec:context}) and \texttt{recall}, though the VLM still sees objects as marks on the semantic map and by name in what \texttt{move} returns.
SR then drops by 10.2 points with the open-weight VLM and 7.8 with the cheaper one, but only 0.8 with the capable one, and SPL by 13.6 and 14.0 with the first two.
Removing the semantic map raises token-equivalents by 10\% to 19\% with every VLM, and removing the text map only with the weaker VLMs.

\begin{table}[t]
\centering
\footnotesize
\setlength{\tabcolsep}{4pt}
\resizebox{\linewidth}{!}{%
\begin{tabular}{@{}llr@{\,}lr@{\,}lr@{\,}l@{}}
VLM & Method & \multicolumn{1}{c}{SR$\uparrow$} & & \multicolumn{1}{c}{SPL$\uparrow$} & & \multicolumn{1}{c}{tok.$\downarrow$} & \\
\midrule
\textit{qwen3.8-27b} & \textbf{\methodname} & 64.7 & & 42.9 & & 0.704M &  \\
 & $-$semantic map & 56.1 & {\scriptsize\textcolor{gray}{$-$8.6}} & 37.6 & {\scriptsize\textcolor{gray}{$-$5.3}} & 0.839M & {\scriptsize\textcolor{gray}{$+$19\%}} \\
 & $-$text map & 54.5 & {\scriptsize\textcolor{gray}{$-$10.2}} & 29.3 & {\scriptsize\textcolor{gray}{$-$13.6}} & 1.014M & {\scriptsize\textcolor{gray}{$+$44\%}} \\
\midrule
\textit{gpt-6-luna} & \textbf{\methodname} & 68.6 & & 46.5 & & 0.140M &  \\
 & $-$semantic map & 65.1 & {\scriptsize\textcolor{gray}{$-$3.5}} & 43.6 & {\scriptsize\textcolor{gray}{$-$2.9}} & 0.154M & {\scriptsize\textcolor{gray}{$+$10\%}} \\
 & $-$text map & 60.8 & {\scriptsize\textcolor{gray}{$-$7.8}} & 32.5 & {\scriptsize\textcolor{gray}{$-$14.0}} & 0.156M & {\scriptsize\textcolor{gray}{$+$11\%}} \\
\midrule
\textit{gpt-6.1-sol} & \textbf{\methodname} & 82.4 & & 56.2 & & 0.096M &  \\
 & $-$semantic map & 80.4 & {\scriptsize\textcolor{gray}{$-$2.0}} & 55.4 & {\scriptsize\textcolor{gray}{$-$0.8}} & 0.107M & {\scriptsize\textcolor{gray}{$+$11\%}} \\
 & $-$text map & 81.6 & {\scriptsize\textcolor{gray}{$-$0.8}} & 50.1 & {\scriptsize\textcolor{gray}{$-$6.1}} & 0.095M & {\scriptsize\textcolor{gray}{$-$1\%}} \\
\end{tabular}
}

\captionof{table}{\textbf{Working memory~--}
Removing semantic map or text map from the working memory, on 36 episodes of~\cref{tab:costs}.
SR and SPL in \%, with gray numbers giving the change from \methodname.
Tok.\ gives the token-equivalents per episode, with gray numbers giving the relative change from \methodname.}
\label{tab:\currfilebase}
\end{table}

\paragraph{Fresh context for each task~--~\Cref{tab:abl_fresh_context}.}
Starting each task in a fresh conversation, which opens with the task note and the object inventory~(\cref{sec:context}), keeps the context small at a small cost in success.
Keeping the whole episode in one conversation instead raises SR by 3.9 points and SPL by 3.4, but more than doubles the peak context, from 17.1k to 42.5k tokens, and raises the token-equivalents from 0.14M to 0.23--0.43M per episode.

\begin{table}[t]
\centering
\small
\setlength{\tabcolsep}{3pt}
\resizebox{\linewidth}{!}{%
\begin{tabular}{@{}lr@{\,}lr@{\,}lrr@{}}
& \multicolumn{2}{c}{SR$\uparrow$} & \multicolumn{2}{c}{SPL$\uparrow$} & tok.$\downarrow$ & peak context$\downarrow$ \\
\midrule
\textbf{\methodname} & 68.6 & & 46.5 & & 0.14M & 17.1k \\
$-$fresh context & 72.5 & {\scriptsize\textcolor{gray}{$+$3.9}} & 49.9 & {\scriptsize\textcolor{gray}{$+$3.4}} & 0.23--0.43M & 42.5k \\
\end{tabular}
}
\captionof{table}{\textbf{Fresh context~--}
Keeping the whole episode (5--10 tasks) in one conversation, with gpt-6-luna.
SR and SPL in \%, with gray numbers giving the change from \methodname.
Tok.\ gives the token-equivalents per episode, from the best case, with the cache kept across tasks as in our runs, to the worst case, with the cache expired before each task.
Peak is the largest prompt, in tokens, that a model call reads, averaged over episodes.}
\label{tab:\currfilebase}
\end{table}

\paragraph{Targets of \texttt{move}~--~\Cref{tab:abl_entities}.}
The \texttt{move} tool can target an object, an area, a frontier, a link between areas, or a point given by its coordinates~(\cref{sec:tools}), and we remove one kind of target at a time.
Objects matter most: without the object detector, and thus without objects and \texttt{detect}, success drops by 11.0 points and SPL by 15.7, and points take 60\% of moves instead of 7\%, and frontiers 29\% instead of 57\%.
Without frontiers, success drops by 4.7, and points and areas take 35\% and 19\% of moves, up from 7\% and 3\%.
Removing points or areas lowers SR by at most 3.1 and slightly raises SPL.
Without points, objects and areas take 38\% and 10\% of moves, up from 32\% and 3\%.

\begin{table}[t]
\centering
\small
\setlength{\tabcolsep}{3pt}
\resizebox{\linewidth}{!}{%
\begin{tabular}{@{}lr@{\,}lr@{\,}lrrrrr@{}}
& \multicolumn{1}{c}{SR$\uparrow$} & & \multicolumn{1}{c}{SPL$\uparrow$} & & point & area & link & frontier & object \\
\midrule
\textbf{\methodname} & 68.6 & & 46.5 & & 7 & 3 & 1 & 57 & 32 \\
\midrule
$-$points & 65.5 & {\scriptsize\textcolor{gray}{$-$3.1}} & 47.0 & {\scriptsize\textcolor{gray}{$+$0.5}} & -- & 10 & 1 & 51 & 38 \\
$-$areas & 67.8 & {\scriptsize\textcolor{gray}{$-$0.8}} & 47.2 & {\scriptsize\textcolor{gray}{$+$0.7}} & 10 & -- & -- & 60 & 30 \\
$-$frontiers & 63.9 & {\scriptsize\textcolor{gray}{$-$4.7}} & 43.1 & {\scriptsize\textcolor{gray}{$-$3.4}} & 35 & 19 & 8 & -- & 38 \\
$-$objects & 57.6 & {\scriptsize\textcolor{gray}{$-$11.0}} & 30.8 & {\scriptsize\textcolor{gray}{$-$15.7}} & 60 & 9 & 2 & 29 & -- \\
\end{tabular}
}
\captionof{table}{\textbf{Targets of \texttt{move}~--}
Removing one kind of target, with gpt-6-luna.
SR and SPL in \%, with gray numbers giving the change from \methodname.
The last five columns give the share of moves, in \%, to each kind of target.
Without points, the VLM neither reads nor gives coordinates.
Without areas, it also cannot \texttt{move} to a link.}
\label{tab:\currfilebase}
\end{table}

\paragraph{Tool chaining~--~\Cref{tab:abl_chaining}.}
Chaining several tools in one reply lets the VLM set the pace of its own calls~(\cref{sec:tools}). 
Without chaining, success drops by 5.9 points.
With chaining, the VLM calls tools 25\% more often (57.1 vs. 45.7 calls) for about the same number of VLM calls and token-equivalents per episode.

\begin{table}[t]
\centering
\small
\setlength{\tabcolsep}{3pt}
\resizebox{\linewidth}{!}{%
\begin{tabular}{@{}lr@{\,}lr@{\,}lr@{\,}lr@{\,}l@{}}
& \multicolumn{2}{c}{SR$\uparrow$} & \multicolumn{2}{c}{tok.$\downarrow$} & \multicolumn{2}{c}{model calls} & \multicolumn{2}{c}{tool calls} \\
\midrule
\textbf{\methodname} & 68.6 & & 0.14M & & 44.1 & & 57.1 & \\
$-$tool chaining & 62.7 & {\scriptsize\textcolor{gray}{$-$5.9}} & 0.14M & & 43.6 & {\scriptsize\textcolor{gray}{$-$0.5}} & 45.7 & {\scriptsize\textcolor{gray}{$-$11.4}} \\
\end{tabular}
}
\captionof{table}{\textbf{Tool chaining~--}
Removing tool chaining, with gpt-6-luna.
Each reply then calls one tool.
SR in \%, and the other columns are means per episode.
Tool calls exceed model calls even without chaining, since the opening sweep~(\cref{sec:memory}) counts as a \texttt{move} and refused calls count as tool calls.
In gray, change wrt \methodname.}
\label{tab:\currfilebase}
\end{table}

\section{Conclusions}
\label{sec:conclusions}

We presented \methodname, a training-free search agent that keeps its memory outside the VLM and lets the VLM decide what to read and when it is next called.
Across four VLMs on GOAT-Bench, \methodname succeeds most often while spending the fewest or nearly the fewest tokens.
With the cheaper VLM, it succeeds more often than prior zero-shot agents running on a far more expensive VLM.
On HM3D-OVON, it succeeds more often on unseen categories than the strongest policy trained on the benchmark.
These results suggest that, for search, how an agent stores its evidence and how it calls the VLM matter as much as which VLM it calls.

\paragraph{Limitations and future work.}
The visual memory of \methodname grows mainly with the explored floor, since it keeps posed frames of every part of the floor that \methodname has seen (\cref{sec:memory}).
In our indoor scenes, it stays small~(\cref{tab:abl_perception}).
Larger environments, such as whole buildings, would need to compress or prune it; we leave this for future exploration. 

We also assume a static scene and known poses.
Objects that could move would stay at their old places in the scene memory, where the agent would look for them.
On a real robot, poses come from localization, and its drift would misplace frames and objects in the scene memory.
Our agent also only moves and looks, so it cannot open drawers or cabinets, although the Stretch robot can.
Adding tools that use the arm would let it search inside them.
We evaluate only in simulation, and testing \methodname on a real robot is the next step.
We plan to release the code, prompts, and tool definitions upon acceptance.

\iftoggle{cvprfinal}{%
\paragraph{Acknowledgments.} This work was carried out at University College London and completed at Simon Fraser University, with support from Mitacs and Simon Fraser University through the Mitacs Globalink Research Award program.
We used LLMs to check grammar, assist with the literature search, and help develop the evaluation code; the authors take full responsibility for the content of the paper.
}{%

\newpage
\paragraph{LLM Usage Statement.}
We used ChatGPT (OpenAI) and Claude (Anthropic) to check grammar and improve the flow of the main text and \SupplementaryMaterial{}.
Claude also provided reviewer-style feedback on the full manuscript. 
We reviewed and revised all LLM-assisted text. 
We used LLMs and Google's AI-assisted search to identify relevant literature, then selected the papers discussed in the related work and verified all references.

We used LLMs to help develop the evaluation code and set up existing benchmarks and baselines using public reference implementations we provided.
We also used LLMs to assist with hyperparameter searches, monitor experiments, and check that the method described in the manuscript matched the implementation.

The authors developed the research ideas and method, formulated all claims, and drew all conclusions.
The authors take full responsibility for the paper.
}

{
    \small
    \bibliographystyle{ieeenat_fullname}
    \bibliography{main}
}

\clearpage
\setcounter{page}{1}
\renewcommand{\thepage}{S\arabic{page}}
\maketitlesupplementary
\appendix

\section{Implementation details}
\label{sec:supp_impl}
To reproduce the search policy in \Cref{sec:method}, we specify when the robot captures observations, how it updates the map, and how local routines execute tool calls.
These settings describe the configuration used for \methodname.
\Cref{sec:supp_experiments} specifies the evaluation protocol and reports additional ablations.
\Cref{sec:supp_more_results} provides a case study of the episode in \cref{fig:trajectories} and additional trajectories.

\subsection{Capture scheduling}
\label{sec:supp_memory}
To avoid processing the same views repeatedly, we schedule captures by motion and skip routes already covered by the current detector vocabulary.
A capture becomes due after 0.25\,m of travel or 30\textdegree{} of accumulated rotation.
During a walk, we skip it when the robot's cell and the next 0.25\,m of its route contain observed, unblocked floor already searched with that vocabulary.
A turn in place captures at each 30\textdegree{} heading not yet captured from that position.

Adding a new detector name changes which earlier observations count as coverage.
We normalize case, underscores, and whitespace before testing whether a name is new.
Names already in the fixed vocabulary or added earlier do not change coverage.
A new name applies to subsequent captures only, since re-detecting the archive would cost a detector pass per stored frame, and revisiting a previously surveyed route collects new evidence for it.
Dynamic scenes or longer deployments would require invalidating outdated frames.

\subsection{Map construction}
\label{sec:supp_mapping}
To separate traversable floor from obstacles, we classify depth returns on a grid with 4\,cm cells.
We retain depths from 0.5\,m to the configured perception range, 5\,m on GOAT-Bench and 3\,m on HM3D-OVON.
After excluding detected-object pixels, we estimate the floor surface from the most frequent height, rounded to centimeters, between 30\,cm below and 15\,cm above the robot's feet.
Returns within 8\,cm of that surface count as floor.
A cell counts as wall when its returns span both the obstacle band, from 15\,cm to the robot's height, and the wall band, from 1.5 to 2.1\,m above the grid floor.
Other returns in the obstacle band count as obstacles.

We preserve area references as the observed floor grows.
After Voronoi-based segmentation~\cite{Bormann16}, each old area passes its identifier to the new region with the largest overlap, and a region that receives no identifier takes a new one.
When several old areas select the same region, it keeps the identifier with the largest overlap.
Each other identifier ends and passes its room label and visit state to that region; a label already held there is kept, with the absorbed one attached.
We assign an object to the area containing most of its observed cells, while an object resting on another inherits its supporting object's area.

We recompute frontiers from the boundary between observed floor and unexplored space.
A floor cell is a candidate when at least one of its eight neighbors has no depth return.
We exclude unexplored pockets enclosed by observed cells, cluster the remaining candidates, discard clusters narrower than the robot, and assign each cluster to an area.
A surviving frontier retains its identifier, and a new frontier receives an identifier not previously issued in the episode.

\begin{table}[t]
\centering
\small
\setlength{\tabcolsep}{5pt}
\renewcommand{\arraystretch}{1.15}
\begin{tabular}{@{}ll@{}}
Action & Effect \\
\midrule
\texttt{move\_forward}                    & Move 0.25\,m forward \\
\texttt{turn\_left}, \texttt{turn\_right} & Rotate 30\textdegree{} \\
\texttt{look\_up}, \texttt{look\_down}    & Tilt the camera 30\textdegree{} \\
\texttt{stop}                             & End the task \\
\end{tabular}
\captionof{table}{\textbf{Habitat agent actions~--}
A task ends at \texttt{stop} or after 500 actions.}
\label{tab:\currfilebase}
\end{table}

\subsection{Map rendering}
\label{sec:supp_map}
To keep successive map images spatially consistent, we retain their extent as the robot explores.
The image uses one pixel per grid cell, with the positive $y$ axis pointing up, and includes a 0.25\,m margin around the observed map.
We draw the floor and area fills beneath walls, objects, and frontiers, then overlay the trajectory, robot pose, and area identifiers.
For each object cell, we use the category group with the most supporting pixels across observations.
Adjacent areas receive different colors while a free color remains.
Cells outside the current view blend 55\% toward the gray background, while frontiers and objects found under added names retain their colors.
\Cref{fig:working_memory} illustrates the resulting semantic view.

\subsection{Tool arguments and execution}
\label{sec:supp_skills}
\Cref{tab:supp_skills} lists the tool arguments and returned information.
The \texttt{move}, \texttt{reveal}, \texttt{path}, and \texttt{finish} calls require a short reason, which remains in the conversation with the call.
A named object resolves to the nearest matching instance within 0.5\,m of its supplied point, allowing an earlier reference to remain usable after the estimated object location changes.
Without an explicit facing direction, \texttt{move} turns toward an object target and otherwise surveys 60\textdegree{} to each side on arrival.

For \texttt{reveal}, we rank archived frames according to the requested target.
For an object, we prefer the largest detected image box, then the nearest camera, then the most recent capture.
For an area, frontier, link, or point, we first require depth coverage of target cells.
We rank these frames by how close the target's representative point lies to the image center, rounded to tenths of the image half-diagonal, then by the number of target cells reached and by recency.
For a camera pose, we minimize horizontal distance plus angular distance weighted at 1\,m per 60\textdegree{}, again preferring the newest capture in a tie.
Retrieved frames reach the VLM with at most 512 pixels on the longer side.

\begin{table}[t]
\centering
\footnotesize
\setlength{\tabcolsep}{4pt}
\renewcommand{\arraystretch}{1.15}
\begin{tabularx}{\linewidth}{@{}l>{\raggedright}X>{\raggedright\arraybackslash}X@{}}
Tool & Parameters & Result \\
\midrule
\multicolumn{3}{@{}l}{\textit{Moving}} \\
\texttt{move}$^\dagger$ & point, entity, or link, optional facing & arrival status, meters walked, pose of the agent, objects first seen on the way, objects in view where the agent stops \\
\texttt{finish}$^\dagger$ & answer: an object, point, camera pose, area, or none & the end of the task, and for an object answer, the meters walked to the object \\
\texttt{path} & up to eight points, entities, or links & per entry, walking distance, links crossed, meters over unexplored floor \\
\midrule
\multicolumn{3}{@{}l}{\textit{Memory}} \\
\texttt{recall} & up to eight points, entities, or object categories, radius & per entry, what the scene memory holds about it \\
\texttt{note} & up to eight points or entities, each with a short text & per note, whether it was set, cleared, or refused \\
\midrule
\multicolumn{3}{@{}l}{\textit{Perception}} \\
\texttt{reveal} & up to four points, entities, or camera poses & per entry, the stored frame that shows it best, attached to the next model call \\
\texttt{detect} & up to eight object names & per name, whether it was added to the detector vocabulary
\end{tabularx}
\captionof{table}{\textbf{Tool interface~--} The model supplies typed arguments and reads the returned information.
Tools marked with $^\dagger$ issue robot actions that count against the task budget.
Other tools read or update scene memory.}
\label{tab:\currfilebase}
\end{table}

\paragraph{Local navigation.}
\label{sec:supp_navigation}
\leavevmode
To execute a route, we turn toward successive waypoints in 30\textdegree{} increments and move forward in 0.25\,m steps.
The planner treats unknown cells as free and updates the route as observations reveal obstacles.
After a collision, the controller tries headings within 90\textdegree{} of the next waypoint, allowing at most three collision recoveries per walk.
For an object target, it searches reachable floor near a 20\,cm standoff from the observed object box, using line-of-sight checks to select an approach.
This distance approximates the closest approach allowed by the robot's footprint on the grid.

\paragraph{Last-mile approach.}
An object answer names an observed instance, so its approach is determined: the robot walks to a standoff from the instance's box, as in MSGNav~\cite{Huang26} and 3D-Mem~\cite{Yang25}, which navigate to the object their VLM selects.
A \texttt{finish} with an object answer therefore runs this walk before stopping, and the robot turns to face the object on arrival.
When no route exists or the collision recoveries are spent, the walk ends and the task closes where the robot stands.
A point or area answer estimates where the goal lies without an observed instance to approach.
A \texttt{move} to a point, which is exact to a 4\,cm grid cell, also gives the VLM a precise last-mile approach before it finishes.
Such an answer closes the task where the robot stands, and the \texttt{finish} description in settings without object targets instructs the VLM to \texttt{move} to the estimated position first, so that it sees where the robot arrived before it commits.

\subsection{Budgets and context compression}
\label{sec:supp_interface}
We bound each task by 500 robot actions, including stop, and 100 decision rounds.
A decision round can contain several tool calls, so this limit does not count individual tools.
We reserve the final robot action for stopping and ask the VLM to finish when the motion budget is exhausted.
If it does not finish or exhausts its decision rounds, the controller closes the task as a failure and advances to the next request.
Task-note and context-summary requests are separate from these decision rounds.

The reference run uses gpt-6.1-sol through Codex at medium reasoning effort and a configured context window of 200,000 tokens.
We request a summary when context usage reaches 85\% of this configured window, retain the latest four rounds, and add the observed-object inventory to the compressed context.
We use provider-reported input-token counts when available and estimate context size otherwise.

\section{Experimental details}
\label{sec:supp_experiments}
To compare search policies under the same physical constraints, we evaluate our runs with a shared simulator, robot, camera, and success check.
The protocol below specifies episode selection, preprocessing, action accounting, and token costs.
The additional results test a stricter stopping criterion and separate the effects of individual tools.

\subsection{Episodes and simulator}
\label{sec:supp_episodes}
The GOAT-Bench val\_unseen split contains 10 episodes per scene.
For the cost comparison, we select the second episode of each scene, giving 36 episodes.
We omit description tasks longer than 55 words, following the dataset loader used by GOAT-Bench, MSGNav, and 3D-Mem.
For each image goal, we render the reference image once using the supplied camera pose and field of view at 512 pixels per side.
Every method we run receives the same goal image.
\Cref{fig:supp_requests} gives examples of the requests within an episode.

\begin{figure}[t]
    \centering
    \begingroup
    \setlength{\fboxsep}{4pt}
    \setlength{\fboxrule}{0.4pt}
    \newsavebox{\requestphotobox}
    \newsavebox{\requestgraybox}
    \newcommand{\requestgrayphoto}[1]{%
        \sbox{\requestphotobox}{\includegraphics[height=\requestphotoheight,trim=#1,clip]{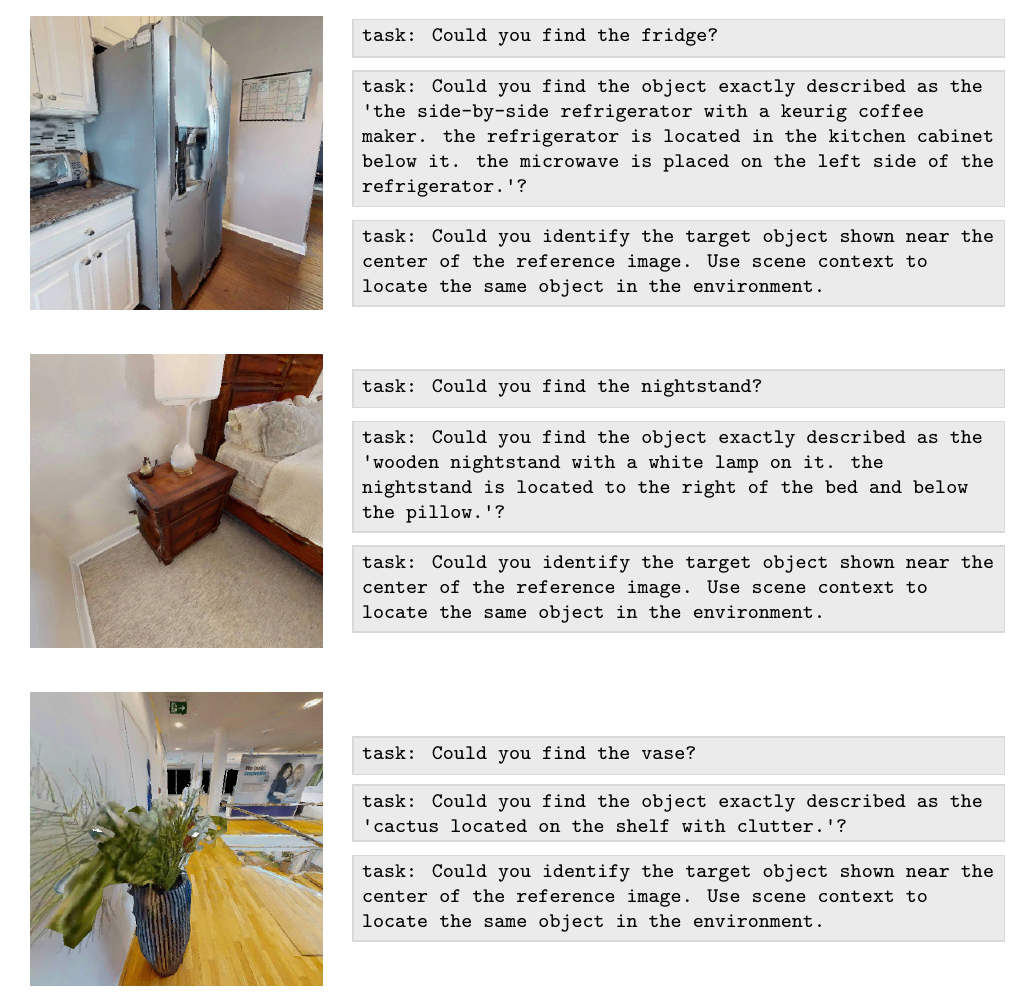}}%
        \sbox{\requestgraybox}{%
            \rlap{\usebox{\requestphotobox}}%
            \pdfliteral{q /RequestGray gs 0 g 0 0 10000 10000 re f Q}%
            \pdfliteral{q /RequestFade gs 1 g 0 0 10000 10000 re f Q}%
            \phantom{\usebox{\requestphotobox}}%
        }%
        \pdfxform attr {/Group << /S /Transparency /I true /CS /DeviceRGB >>}
            resources {/ExtGState << /RequestGray << /Type /ExtGState /BM /Color >> /RequestFade << /Type /ExtGState /BM /Normal /ca 0.60 >> >>} \requestgraybox
        \leavevmode\pdfrefxform\pdflastxform
    }
    \newsavebox{\requestfirstprompt}
    \sbox{\requestfirstprompt}{%
    \begin{minipage}[c]{0.70\linewidth}
        \fcolorbox{black!20}{black!3}{%
            \begin{minipage}{\dimexpr\linewidth-2\fboxsep-2\fboxrule\relax}
                \small
                \textit{First request: category}\\
                ``Find a fridge.''
            \end{minipage}%
        }
    \end{minipage}%
    }
    \newsavebox{\requestnextprompt}
    \sbox{\requestnextprompt}{%
    \begin{minipage}[c]{0.70\linewidth}
        \fcolorbox{black!20}{black!3}{%
            \begin{minipage}{\dimexpr\linewidth-2\fboxsep-2\fboxrule\relax}
                \small
                \textit{Next request: description}\\
                ``Find the wooden nightstand with a white lamp on it.''
            \end{minipage}%
        }
    \end{minipage}%
    }
    \newsavebox{\requestlaterprompt}
    \sbox{\requestlaterprompt}{%
    \begin{minipage}[c]{0.70\linewidth}
        \fcolorbox{black!20}{black!3}{%
            \begin{minipage}{\dimexpr\linewidth-2\fboxsep-2\fboxrule\relax}
                \small
                \textit{Later request: image}\\
                ``Find the object at the center of this image.''
            \end{minipage}%
        }
    \end{minipage}%
    }
    \newlength{\requestphotoheight}
    \setlength{\requestphotoheight}{\dimexpr\ht\requestfirstprompt+\dp\requestfirstprompt\relax}
    \ifdim\dimexpr\ht\requestnextprompt+\dp\requestnextprompt\relax>\requestphotoheight
        \setlength{\requestphotoheight}{\dimexpr\ht\requestnextprompt+\dp\requestnextprompt\relax}
    \fi
    \ifdim\dimexpr\ht\requestlaterprompt+\dp\requestlaterprompt\relax>\requestphotoheight
        \setlength{\requestphotoheight}{\dimexpr\ht\requestlaterprompt+\dp\requestlaterprompt\relax}
    \fi
    \textit{One episode in one environment}
    \par\smallskip
    \begin{minipage}[c]{0.25\linewidth}
        \centering
        \requestgrayphoto{30bp 696bp 700bp 16bp}
    \end{minipage}\hfill
    \usebox{\requestfirstprompt}
    \par\smallskip
    \begin{minipage}[c]{0.25\linewidth}
        \centering
        \requestgrayphoto{30bp 359bp 700bp 354bp}
    \end{minipage}\hfill
    \usebox{\requestnextprompt}
    \par\smallskip
    \begin{minipage}[c]{0.25\linewidth}
        \centering
        \includegraphics[height=\requestphotoheight,trim=30bp 21bp 700bp 692bp,clip]{fig/request_examples.png}
    \end{minipage}\hfill
    \usebox{\requestlaterprompt}
    \endgroup
    \caption{
    \textbf{One episode, multiple requests~--} The agent answers requests one after another in the same environment, receiving each new request only after the previous search ends.
    It cannot access future requests and does not know how many requests the episode contains.
    The first two photographs illustrate the targets (i.e. not provided to the agent), and the third is the reference image supplied with its request.
    }
    \label{fig:\currfilebase}
\end{figure}

We use a cylindrical Stretch body~\cite{Kemp22} with a height of 1.41\,m and a radius of 0.17\,m.
Following the camera configuration of 3D-Mem~\cite{Yang25}, we place the camera 1.5\,m above the base, tilt it 30\textdegree{} downward, and render 1280 pixels per side with a 120\textdegree{} field of view.
\Cref{tab:supp_actions} lists the discrete robot actions.
We rebuild the navigation mesh for this body and disable sliding along walls.
We render back faces of scene triangles to prevent holes in the scan from exposing space outside the building, without changing the navigation mesh or semantic annotations.

On HM3D-OVON, we follow the setup of the benchmark~\cite{Yokoyama24ovon}: a Stretch robot with a forward-facing camera 1.31\,m above the floor, rendering $360 \times 640$ pixels with a $42^\circ$ horizontal field of view.

Our agent and its variants remain on the episode's starting floor.
The MSGNav and 3D-Mem configurations also limit their mapping to the starting-floor region.
We retain goals on other floors in the evaluation, so an unreachable goal counts as a failure.

\subsection{Success and path efficiency}
\label{sec:supp_success}
We measure success from the robot's stopping position relative to the benchmark's goal viewpoints.
We snap these viewpoints to the rebuilt navigation mesh and use the shortest geodesic distance to an accepted viewpoint.
A task must end through a model-issued stop within the action budget, and the final heading does not affect success.
For category requests, the accepted goals include the benchmark's matching instances and child categories, while image and description requests identify one instance.

The evaluator records the final goal distance and uses a strict 0.25\,m threshold for its native success score.
The main GOAT-Bench comparison reports a 1\,m threshold, matching the 3D-Mem evaluation protocol~\cite{Yang25}.
We also report the same runs at 0.25\,m in \Cref{sec:supp_strict}, and use 0.25\,m for HM3D-OVON~\cite{Yokoyama24ovon}.
For SPL, the reference path starts at the beginning of the current task and ends at the nearest accepted viewpoint.
Rescoring the recorded stopping distance changes the criterion without rerunning the policy.

\subsection{Baseline configurations}
\label{sec:supp_baselines}
We run MSGNav and 3D-Mem from their public implementations with the shared sensors and perception, and patch their runners to enforce the robot-action budget.
Their own planning-step limits also apply.
We replay their trajectories in our simulator and score them with the same evaluator as \methodname.
Between reported poses, we reconstruct a shortest route on the navigation mesh and count its length and turns, falling back to the straight-line distance if no route exists.
For continuous motion, we convert cumulative distance, yaw rotation, and camera pitch travel to whole actions by dividing by 0.25\,m, 30\textdegree{}, and 30\textdegree{}, respectively, and rounding each total upward.
The difference between episode totals at successive task boundaries gives the task's motion count, and stopping adds one action.
These counts are lower bounds on the motion of MSGNav and 3D-Mem.
The shortest route between recorded poses omits any detour or collision recovery the method makes between them.
Rounding each running total once, rather than each motion, also counts no more actions than discrete motion would.

The \unpaced baseline receives the current camera frame and selects between \texttt{step} and \texttt{finish}.
A \texttt{step} turns by up to 180\textdegree{} and moves forward by up to 1\,m, stopping early at a collision.
It keeps one conversation across the episode and uses no detector or scene-memory tools.
Its action budget remains 500 per task, while a separate limit of 2,000 decision rounds prevents loops of calls that do not move the robot.

The \baseline variant disables the detector, area fills, and the \texttt{recall}, \texttt{detect}, and \texttt{note} tools.
It retains geometric mapping, frontier targets, archived-frame retrieval, and route queries.
Its movement targets are points and frontiers.
Like \methodname, it opens a fresh conversation for each task and retains the task note, with a limit of 100 decision rounds per task.

\subsection{Token costs}
\label{sec:supp_cost}
We compute token costs from the usage reported by each provider.
A token-equivalent weights a token by its price relative to an uncached input token of the same model.
\Cref{tab:supp_cost} gives the weights for cached input, cache writes, and output, including reasoning tokens.
These weights let us compare context-management choices within a model, while the base price relates costs across models.

On the full val\_unseen split, the \methodname and \baseline runs use Codex for gpt-6.1-sol and the OpenAI API for gpt-6-luna.
The cost comparison on 36 episodes uses the OpenAI API for these agents, except for gpt-6-astra, which uses Codex.
We replace Codex's coding-agent instructions with minimal assistant instructions and supply the navigation prompt as developer instructions.
For qwen3.8-27b, we use the cloud-deployment rates in \Cref{tab:supp_cost}.

\Cref{tab:supp_context} reports mean peak context per episode and per task for \methodname and \baseline alongside the mean peak context per task reported by NavHarness.
With gpt-6-astra, the one model both works report, the mean peak context per task of \methodname is 8.4k tokens against 23.2k for NavHarness, about a third.
Across all four models, the per-task peak of \methodname stays between 8.4k and 12.8k tokens, below both NavHarness entries.
The per-episode peak covers every task of an episode and stays below the NavHarness per-task peak for \methodname with the three GPT models; \methodname with qwen3.8-27b and \baseline with gpt-6-luna exceed it, at 26.1k and 26.5k.
The peak context decreases with model strength, from 26.1k with qwen3.8-27b to 13.6k with gpt-6.1-sol per episode.

\subsection{Stricter stopping criterion}
\label{sec:supp_strict}
The relative performance of \methodname and \baseline persists under the 0.25\,m criterion of the released GOAT-Bench code~\cite{Khanna24}~(\cref{tab:supp_strict}).
With gpt-6.1-sol, their success rates remain close, while \methodname retains higher SPL.
With gpt-6-luna, the success gap widens compared with the 1\,m evaluation.

\begin{table}[t]
\centering
\footnotesize
\setlength{\tabcolsep}{5pt}
\begin{tabular*}{\linewidth}{@{\extracolsep{\fill}}lrrrr@{}}
VLM & input & cache read & cache write & output \\
\midrule
\textit{qwen3.8-27b} & 0.4 & 0.0975$\times$ & 1$\times$ & 31.25$\times$ \\
\textit{gpt-6-luna} & 1 & 0.1$\times$ & 1.25$\times$ & 5$\times$ \\
\textit{gpt-6.1-sol} & 20 & 0.05$\times$ & 1.25$\times$ & 5$\times$ \\
\textit{gpt-6-astra} & 100 & 0.1$\times$ & 1.25$\times$ & 5$\times$
\end{tabular*}
\captionof{table}{\textbf{Token equivalents~--}
Base is the price of an uncached input token relative to gpt-6-luna, as in~\Cref{tab:costs}.
Cache read, cache write, and output give the price of a token as a multiple of the base of the same model.
qwen3.8-27b uses the rate of a cheapest cloud provider with an average $64$--$77$\% cache hit rate. 
Output includes reasoning tokens.}
\label{tab:\currfilebase}
\end{table}

\begin{table}[tb]
\centering
\footnotesize
\setlength{\tabcolsep}{5pt}
\begin{tabular*}{\linewidth}{@{\extracolsep{\fill}}lccc@{}}
 & & \multicolumn{2}{c}{peak context$\downarrow$} \\
\cmidrule(l){3-4}
Method/VLM & Episodes & per episode & per task \\
\midrule
\multicolumn{4}{@{}l}{\textbf{\methodname}} \\
\quad \textit{qwen3.8-27b}  & 360 & 26.1k & 12.8k \\
\quad \textit{gpt-6-luna}   & 360 & 18.6k & 9.8k \\
\quad \textit{gpt-6.1-sol}  & 360 & 13.6k & 8.4k \\
\quad \textit{gpt-6-astra}  & 36  & 13.3k & 8.4k \\
\midrule
\multicolumn{4}{@{}l}{\baseline} \\
\quad \textit{gpt-6-luna}   & 360 & 26.5k & 13.9k \\
\quad \textit{gpt-6.1-sol}  & 360 & 13.4k & 7.3k \\
\quad \textit{gpt-6-astra}  & 36  & 11.8k & 6.8k \\
\midrule
\multicolumn{4}{@{}l}{NavHarness, as reported~\cite{ZhaoX26}} \\
\quad Opus 5                & --  & --    & 20.7k \\
\quad \textit{gpt-6-astra}  & --  & --    & 23.2k
\end{tabular*}
\captionof{table}{\textbf{Peak context~--}
The peak context is the largest prompt, in tokens, that a model call reads in an episode or a task.
We give its mean over GOAT-Bench val\_unseen.}
\label{tab:\currfilebase}
\end{table}

\begin{table}[tb]
\centering
\footnotesize
\setlength{\tabcolsep}{5pt}
\begin{tabular*}{\linewidth}{@{\extracolsep{\fill}}llrrr@{\hspace{1.5ex}}}
 & & \multicolumn{2}{c}{per task} & \multicolumn{1}{c}{per episode} \\
\cmidrule(lr){3-4} \cmidrule(l){5-5}
VLM & Method & SR$\uparrow$ & SPL$\uparrow$ & SR$\uparrow$ \\
\midrule
\textit{qwen3.8-27b} & \textbf{\methodname} & 56.1 & 35.5 & 8.1 \\
\midrule
\textit{gpt-6-luna} & \textbf{\methodname} & 59.3 & 40.6 & 13.6 \\
 & \baseline & 43.9 & 21.7 & 6.7 \\
\midrule
\textit{gpt-6.1-sol} & \textbf{\methodname} & 73.2 & 50.2 & 23.9 \\
 & \baseline & 72.5 & 42.0 & 22.5
\end{tabular*}

\captionof{table}{\textbf{Stricter stopping criterion~--}
The runs of~\Cref{tab:goat} on all 360 episodes, with the success criterion of the released GOAT-Bench code~\cite{Khanna24}.
SR and SPL are in \%.
Per episode, SR is the share of episodes in which every task succeeds.}
\label{tab:\currfilebase}
\end{table}

\subsection{Additional ablations}
\label{sec:supp_ablations}
To complement the representation and pacing ablations in \Cref{sec:ablations}, we examine support relations, individual tools, and the reasons supplied with tool calls.
These comparisons use the same 36-episode subset as \Cref{tab:costs}.

\paragraph{Main ablations.}
We specify how each variant in \Cref{sec:ablations} is designed.
Without \texttt{detect}, the detector searches its fixed vocabulary alone, and a category request no longer adds its category to the vocabulary.
Without the fixed vocabulary, the detector searches only the names that the VLM adds with \texttt{detect}.
Without the semantic map, the image shows only the spatial map with the robot's pose and trajectory, and the text map and tools stay unchanged.
Without the text map, calls omit the listing of areas, links, and frontiers and the object inventory, and \texttt{recall} is unavailable, since it would return the omitted entries.
Without fresh context, all tasks of an episode share one conversation, and no task note opens the next task.

\paragraph{Support relations.}
Removing support edges affects the models differently~(\cref{tab:supp_abl_support}).
The overall success drop is 8.2 percentage points for qwen3.8-27b, compared with 1.1 points for gpt-6-luna and 1.2 for gpt-6.1-sol.
The description-goal breakdown separates this overall change from the effect on requests that can refer to supporting objects.

\paragraph{Route queries and retrieval.}
The \texttt{path} tool reduces travel on failed searches but does not improve every efficiency measure~(\cref{tab:supp_abl_path}).
With it, failed tasks cover 9.1\,m rather than 13.0\,m on average, while successful tasks cover 6.8\,m rather than 5.5\,m.
SPL is 2.2 percentage points lower, and token-equivalents per episode rise from 0.12M to 0.14M.
Removing \texttt{recall} changes success and SPL little, but increases the mean robot actions per task from 82 to 100.

\begin{figure*}[t]
\centering
\includegraphics[width=\textwidth]{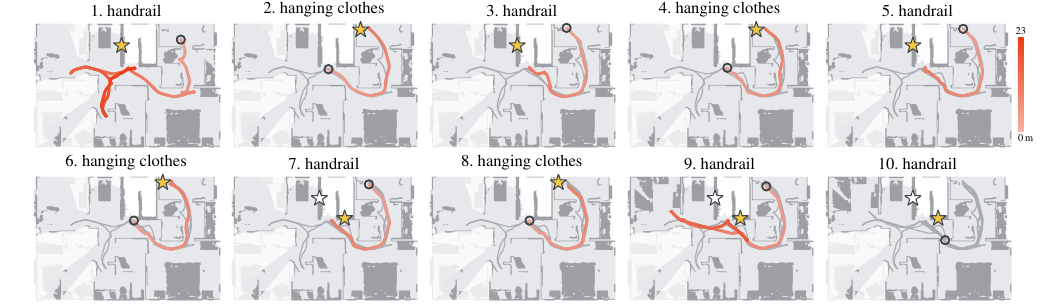}
\captionof{figure}{\textbf{One episode~--} The ten tasks of the \methodname gpt-6-luna episode in \cref{fig:trajectories}.
Each map shows the task's walk from its start over the map surveyed by its end, earlier walks in gray, with the instance it reached and any other accepted instance; walks fade in with the meters walked~(scale at right).
The first task surveys 63\,m$^2$; the later ones survey about 2\,m$^2$ more. \\
\ul{\textit{Legend}}: \startring~start, \goalstar{medalgold}~instance reached, \goalstar{white}~other accepted instance.}
\label{fig:\currfilebase}
\end{figure*}

\begin{table}[t]
\centering
\footnotesize
\setlength{\tabcolsep}{4pt}
\resizebox{\linewidth}{!}{%
\begin{tabular}{@{}llr@{\,}lr@{\,}lr@{\,}l@{}}
 & & \multicolumn{4}{c}{all goals} & \multicolumn{2}{c}{description} \\
\cmidrule(lr){3-6} \cmidrule(l){7-8}
VLM & Method & \multicolumn{2}{c}{SR$\uparrow$} & \multicolumn{2}{c}{SPL$\uparrow$} & \multicolumn{2}{c}{SR$\uparrow$} \\
\midrule
\textit{qwen3.8-27b} & \textbf{\methodname} & 64.7 & & 42.9 & & 57.1 & \\
 & $-$support & 56.5 & {\scriptsize\textcolor{gray}{$-$8.2}} & 36.2 & {\scriptsize\textcolor{gray}{$-$6.7}} & 55.8 & {\scriptsize\textcolor{gray}{$-$1.3}} \\
\midrule
\textit{gpt-6-luna} & \textbf{\methodname} & 68.6 & & 46.5 & & 61.0 & \\
 & $-$support & 67.5 & {\scriptsize\textcolor{gray}{$-$1.1}} & 47.9 & {\scriptsize\textcolor{gray}{$+$1.4}} & 55.8 & {\scriptsize\textcolor{gray}{$-$5.2}} \\
\midrule
\textit{gpt-6.1-sol} & \textbf{\methodname} & 82.4 & & 56.2 & & 70.1 & \\
 & $-$support & 81.2 & {\scriptsize\textcolor{gray}{$-$1.2}} & 55.9 & {\scriptsize\textcolor{gray}{$-$0.3}} & 64.9 & {\scriptsize\textcolor{gray}{$-$5.2}}
\end{tabular}
}

\captionof{table}{\textbf{Support~--}
Removing the support edges of the text map, which record which object rests on another, on the 36 episodes of~\cref{tab:costs}.
SR and SPL in \%, with gray numbers giving the change from \methodname.}
\label{tab:\currfilebase}
\end{table}

\begin{table}[t]
\centering
\footnotesize
\setlength{\tabcolsep}{4pt}
\resizebox{\linewidth}{!}{%
\begin{tabular}{@{}lr@{\,}lr@{\,}lrrrr@{}}
 & \multicolumn{4}{c}{success} & \multicolumn{2}{c}{m walked} & \multicolumn{1}{c}{motion} & \multicolumn{1}{c}{cost} \\
\cmidrule(lr){2-5} \cmidrule(lr){6-7} \cmidrule(lr){8-8} \cmidrule(l){9-9}
Method & \multicolumn{2}{c}{SR$\uparrow$} & \multicolumn{2}{c}{SPL$\uparrow$} & \multicolumn{1}{c}{succ.} & \multicolumn{1}{c}{fail.} & \multicolumn{1}{c}{actn.$\downarrow$} & tok.$\downarrow$ \\
\midrule
\textbf{\methodname} & 68.6 & & 46.5 & & 6.8 & 9.1 & 82 & 0.14M \\
$-$\texttt{path} & 68.2 & {\scriptsize\textcolor{gray}{$-$0.4}} & 48.7 & {\scriptsize\textcolor{gray}{$+$2.2}} & 5.5 & 13.0 & 86 & 0.12M \\
$-$\texttt{recall} & 69.4 & {\scriptsize\textcolor{gray}{$+$0.8}} & 46.0 & {\scriptsize\textcolor{gray}{$-$0.5}} & 7.9 & 11.9 & 100 & 0.13M
\end{tabular}}
\captionof{table}{\textbf{Path and recall~--} Removing the \texttt{path} or the \texttt{recall} tool, with gpt-6-luna.
SR and SPL are in \%, and m walked gives the mean meters walked in tasks that succeed and fail.
Actions gives the robot actions per task, and tok.\ the token-equivalents per episode.
Gray numbers give the change from \methodname.}
\label{tab:\currfilebase}
\end{table}

\begin{table}[t]
\centering
\footnotesize
\setlength{\tabcolsep}{4pt}
\resizebox{\linewidth}{!}{%
\begin{tabular}{@{}lr@{\,}lr@{\,}lr@{\,}lr@{\,}lr@{}}
 & \multicolumn{4}{c}{per task} & \multicolumn{5}{c}{per episode} \\
\cmidrule(lr){2-5} \cmidrule(l){6-10}
Method & \multicolumn{2}{c}{SR$\uparrow$} & \multicolumn{2}{c}{SPL$\uparrow$} & \multicolumn{2}{c}{SR$\uparrow$} & \multicolumn{2}{c}{tok.$\downarrow$} & out.$\downarrow$ \\
\midrule
\textbf{\methodname} & 82.4 & & 56.2 & & 38.9 & & 0.10M & & 3.5k \\
$-$\texttt{note} & 81.6 & {\scriptsize\textcolor{gray}{$-$0.8}} & 56.5 & {\scriptsize\textcolor{gray}{$+$0.3}} & 30.6 & {\scriptsize\textcolor{gray}{$-$8.3}} & 0.10M & & 3.4k \\
$-$reasons & 81.2 & {\scriptsize\textcolor{gray}{$-$1.2}} & 56.0 & {\scriptsize\textcolor{gray}{$-$0.2}} & 33.3 & {\scriptsize\textcolor{gray}{$-$5.6}} & 0.09M & & 2.7k
\end{tabular}
}
\captionof{table}{\textbf{Notes and reasons~--}
Removing the \texttt{note} tool or the reasons behind the tool calls, with gpt-6.1-sol.
SR is in \%.
Per episode, SR is the share of episodes in which every task succeeds.
Out.\ is the output tokens per episode, reasoning included.
Small gray numbers give the change from \methodname.}
\label{tab:\currfilebase}
\end{table}

\paragraph{Notes and reasons.}
With gpt-6.1-sol, notes and call reasons affect completion of whole episodes more than average task success~(\cref{tab:supp_abl_note_reason}).
Removing \texttt{note} lowers task success by 0.8 percentage points and the fraction of episodes in which every task succeeds by 8.3 points.
Removing call reasons lowers these quantities by 1.2 and 5.6 points, respectively.

\paragraph{Tool use across models.}
The models differ in which evidence-management tools they request~(\cref{tab:supp_abl_skill_use}).
For gpt-6-luna, \texttt{recall} accounts for 22.3\% of calls excluding \texttt{finish}, and for qwen3.8-27b 9.6\%, while \texttt{note} stays below 0.5\%.
For gpt-6.1-sol and gpt-6-astra, \texttt{recall} accounts for 2.6\% and 2.5\%, while \texttt{note} accounts for 14.8\% and 13.0\%, respectively.
These shares describe observed tool use, rather than which tools a model requires.

\begin{table}[t]
\centering
\footnotesize
\setlength{\tabcolsep}{5pt}
\resizebox{\linewidth}{!}{%
\begin{tabular}{@{}lrrrrrr@{}}
VLM & \texttt{move} & \texttt{reveal} & \texttt{recall} & \texttt{path} & \texttt{detect} & \texttt{note} \\
\midrule
\textit{qwen3.8-27b} & 55.6 & 20.8 & 9.6 & 8.4 & 5.6 & 0.1 \\
\textit{gpt-6-luna} & 28.3 & 25.8 & 22.3 & 14.0 & 9.2 & 0.4 \\
\textit{gpt-6.1-sol} & 32.7 & 32.6 & 2.6 & 0.6 & 16.6 & 14.8 \\
\textit{gpt-6-astra} & 34.1 & 32.9 & 2.5 & 0.5 & 17.1 & 13.0
\end{tabular}%
}
\captionof{table}{\textbf{Tool use per model~--}
Share of tool calls made by \methodname on all 360 episodes of GOAT-Bench val\_unseen, and for gpt-6-astra on the 36 episodes of~\Cref{tab:costs}.
The shares are in \%, and leave out \texttt{finish}.}
\label{tab:\currfilebase}
\end{table}

\section{Qualitative results and analysis}
\label{sec:supp_more_results}

\subsection{One episode}
\label{sec:supp_episode}

\Cref{fig:supp_episode} follows \methodname with gpt-6-luna on the map through the 10 tasks of the episode in \cref{fig:trajectories}.
The first task, which searches the unknown house, takes 31 model calls and surveys 63\,m$^2$.
Later tasks reuse what the scene memory holds: the model recalls the target, checks its archived frame, and chains these tools in one call before it walks there.
They take 2 to 12 model calls each and survey about 2\,m$^2$ more.

\subsection{Trajectories on GOAT-Bench}
\label{sec:supp_models}
\Cref{fig:supp_goat360} follows \methodname with qwen3.8-27b, gpt-6-luna, and gpt-6.1-sol through four GOAT-Bench episodes, chosen by the share of tasks the three models solve: one that they all solve well, two near each model's average, and one that most of them fail.
gpt-6.1-sol solves the most tasks in every episode.
qwen3.8-27b solves as many tasks as gpt-6-luna, or one fewer, in the first three episodes.
In the fourth episode, qwen3.8-27b and gpt-6-luna search the central rooms and solve one of nine tasks each, while gpt-6.1-sol walks through both wings of the house and solves five.

\begin{figure*}[p]
    \centering
\begin{minipage}[t]{0.3333\linewidth}\centering\makebox[\linewidth]{\fontsize{8}{9}\selectfont \textit{qwen3.8-27b}}\end{minipage}%
\begin{minipage}[t]{0.3333\linewidth}\centering\makebox[\linewidth]{\fontsize{8}{9}\selectfont \textit{gpt-6-luna}}\end{minipage}%
\begin{minipage}[t]{0.3333\linewidth}\centering\makebox[\linewidth]{\fontsize{8}{9}\selectfont \textit{gpt-6.1-sol}}\end{minipage}%
\\[2pt]
\begin{minipage}[t]{0.3333\linewidth}\centering\fontsize{6}{7}\selectfont
\makebox[\linewidth]{7/9 tasks}%
\\[.5pt]\includegraphics[width=.74\linewidth]{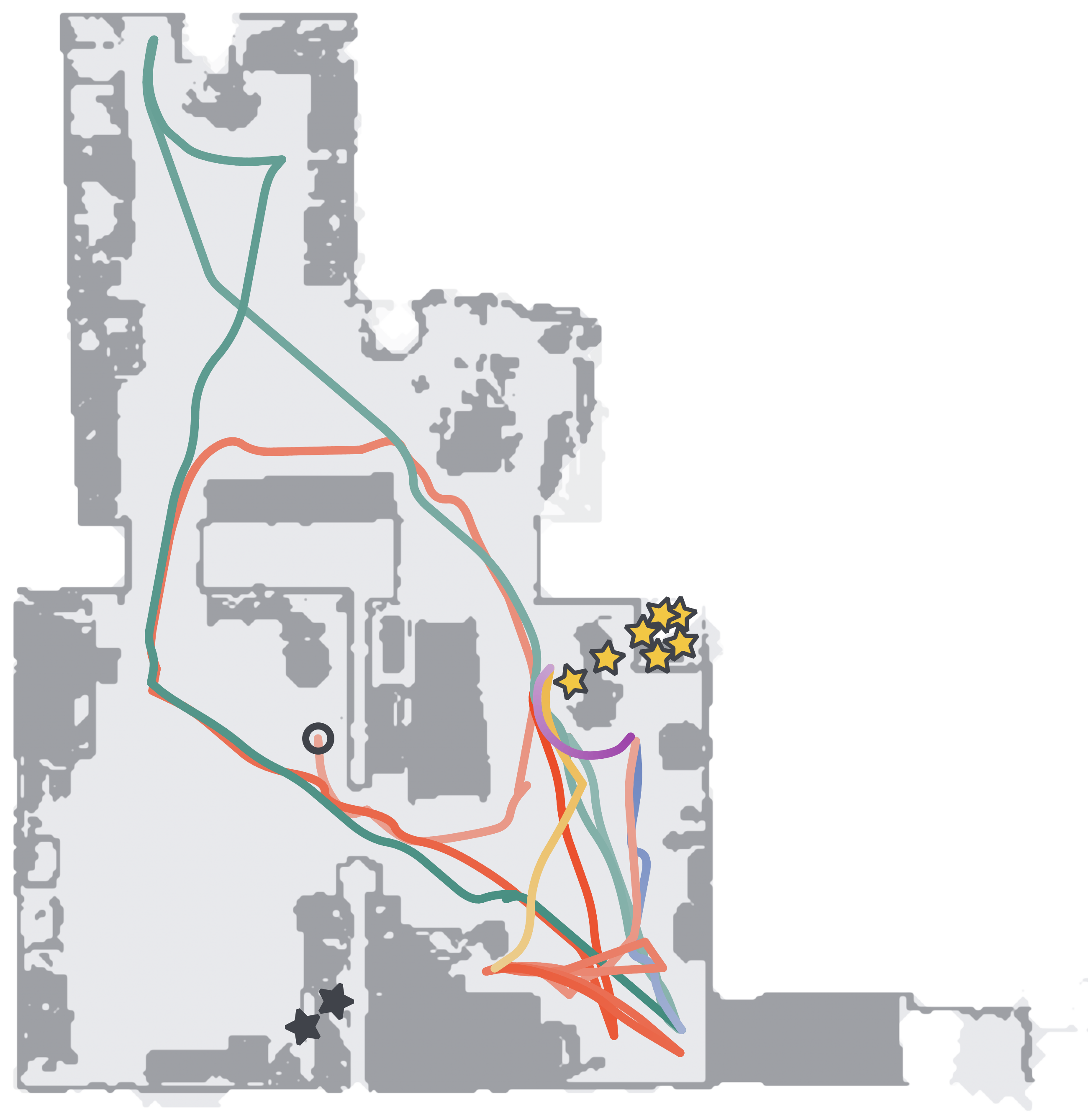}
\\[1pt]\includegraphics[width=.74\linewidth]{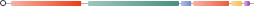}
\\[.5pt]\makebox[\linewidth]{82\,m}
\end{minipage}%
\begin{minipage}[t]{0.3333\linewidth}\centering\fontsize{6}{7}\selectfont
\makebox[\linewidth]{7/9 tasks}%
\\[.5pt]\includegraphics[width=.74\linewidth]{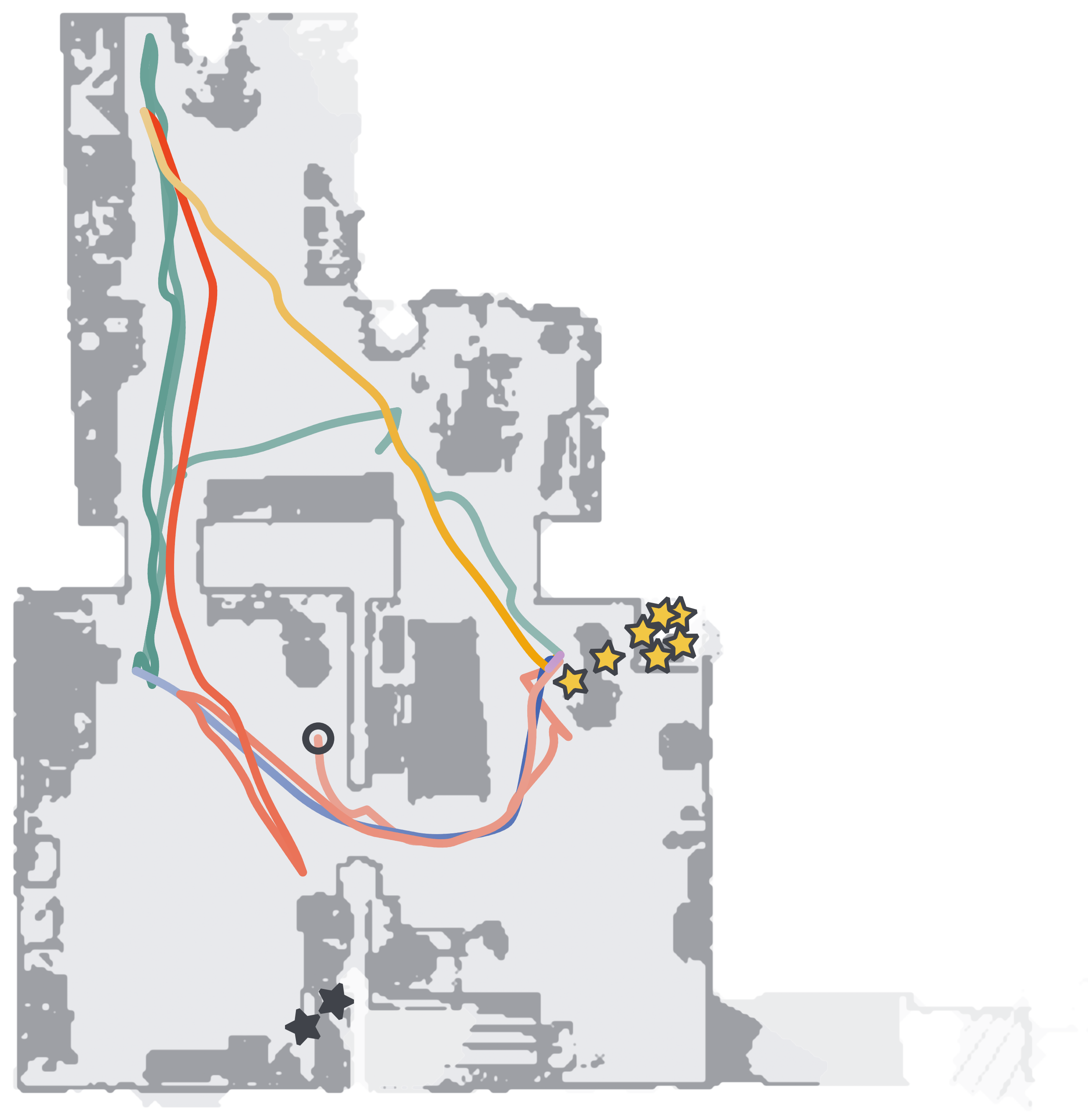}
\\[1pt]\includegraphics[width=.74\linewidth]{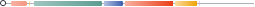}
\\[.5pt]\makebox[\linewidth]{64\,m}
\end{minipage}%
\begin{minipage}[t]{0.3333\linewidth}\centering\fontsize{6}{7}\selectfont
\makebox[\linewidth]{8/9 tasks}%
\\[.5pt]\includegraphics[width=.74\linewidth]{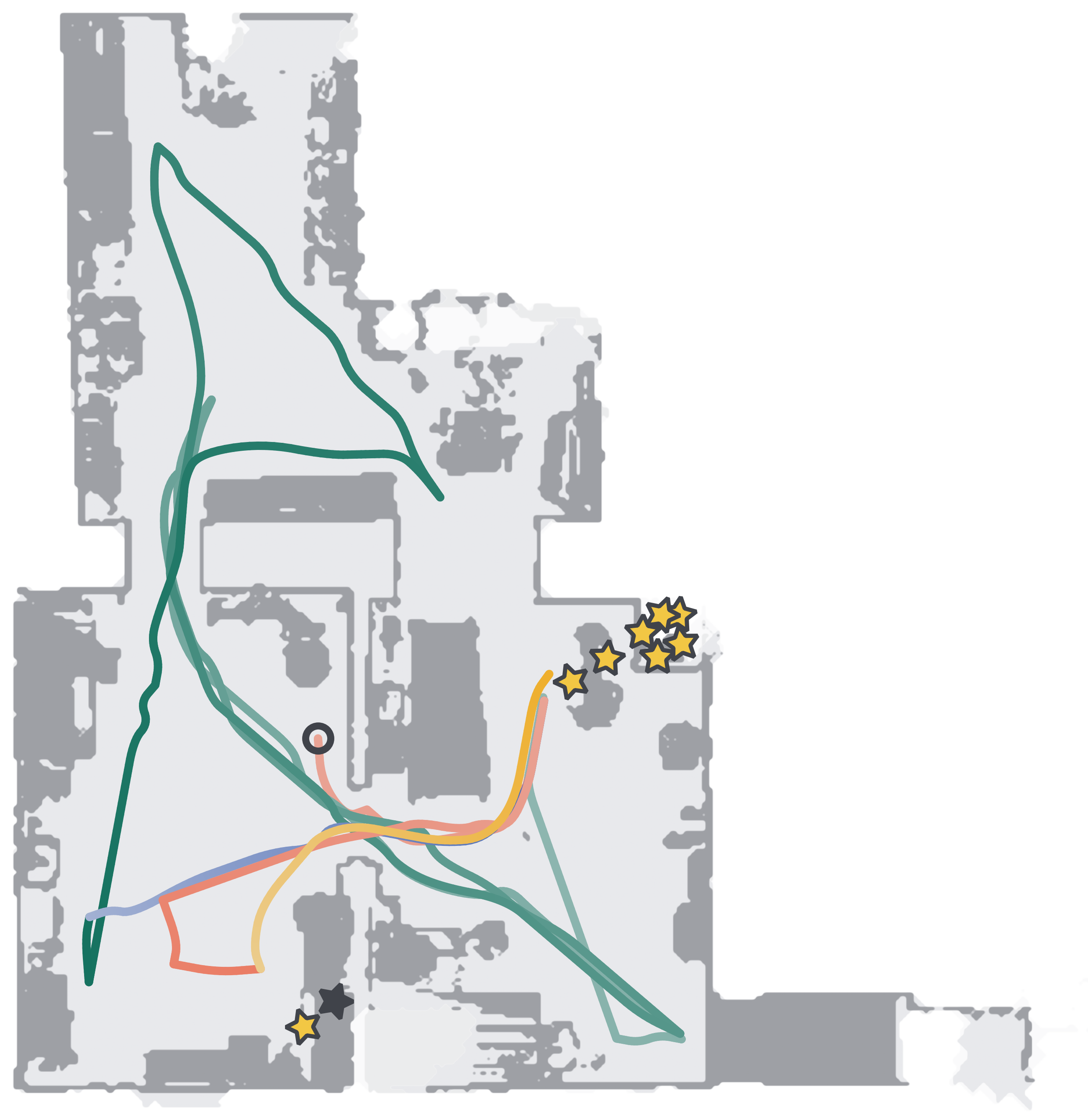}
\\[1pt]\includegraphics[width=.74\linewidth]{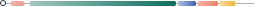}
\\[.5pt]\makebox[\linewidth]{78\,m}
\end{minipage}%
\\[8pt]
\begin{minipage}[t]{0.3333\linewidth}\centering\fontsize{6}{7}\selectfont
\makebox[\linewidth]{6/10 tasks}%
\\[.5pt]\includegraphics[width=.74\linewidth]{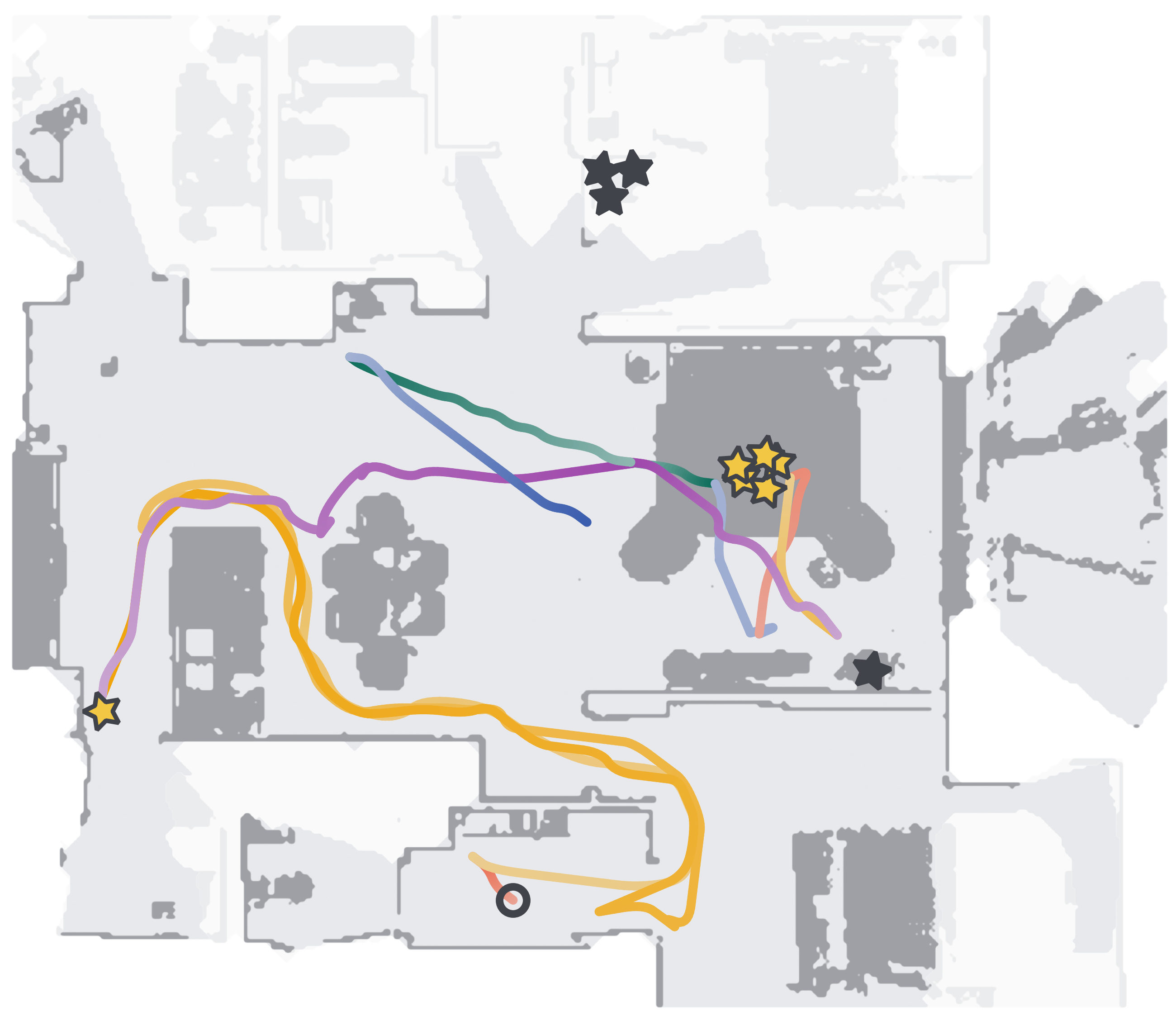}
\\[1pt]\includegraphics[width=.74\linewidth]{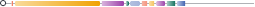}
\\[.5pt]\makebox[\linewidth]{68\,m}
\end{minipage}%
\begin{minipage}[t]{0.3333\linewidth}\centering\fontsize{6}{7}\selectfont
\makebox[\linewidth]{6/10 tasks}%
\\[.5pt]\includegraphics[width=.74\linewidth]{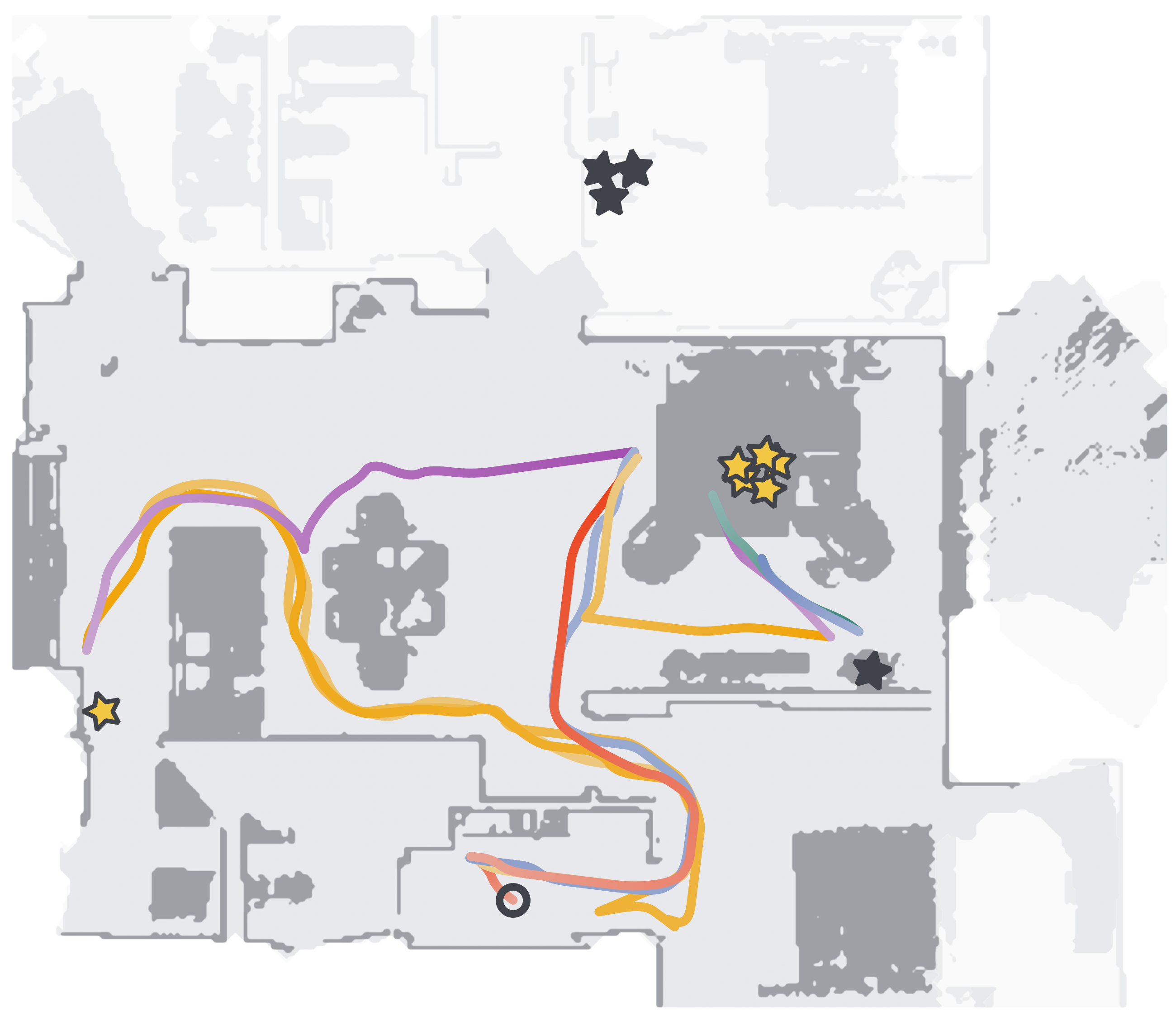}
\\[1pt]\includegraphics[width=.74\linewidth]{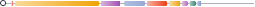}
\\[.5pt]\makebox[\linewidth]{75\,m}
\end{minipage}%
\begin{minipage}[t]{0.3333\linewidth}\centering\fontsize{6}{7}\selectfont
\makebox[\linewidth]{8/10 tasks}%
\\[.5pt]\includegraphics[width=.74\linewidth]{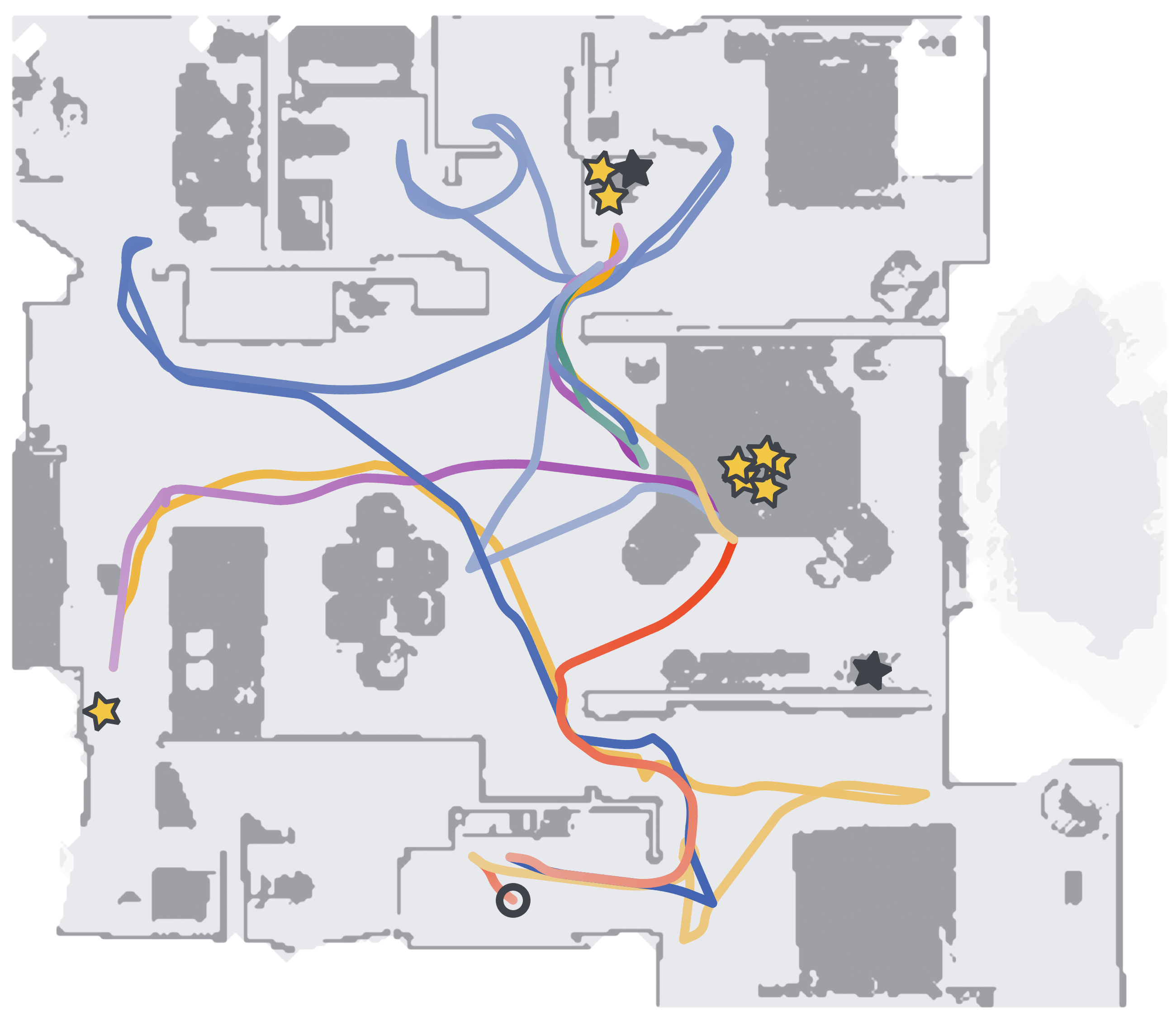}
\\[1pt]\includegraphics[width=.74\linewidth]{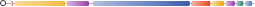}
\\[.5pt]\makebox[\linewidth]{98\,m}
\end{minipage}%
\\[8pt]
\begin{minipage}[t]{0.3333\linewidth}\centering\fontsize{6}{7}\selectfont
\makebox[\linewidth]{5/10 tasks}%
\\[.5pt]\includegraphics[width=.74\linewidth]{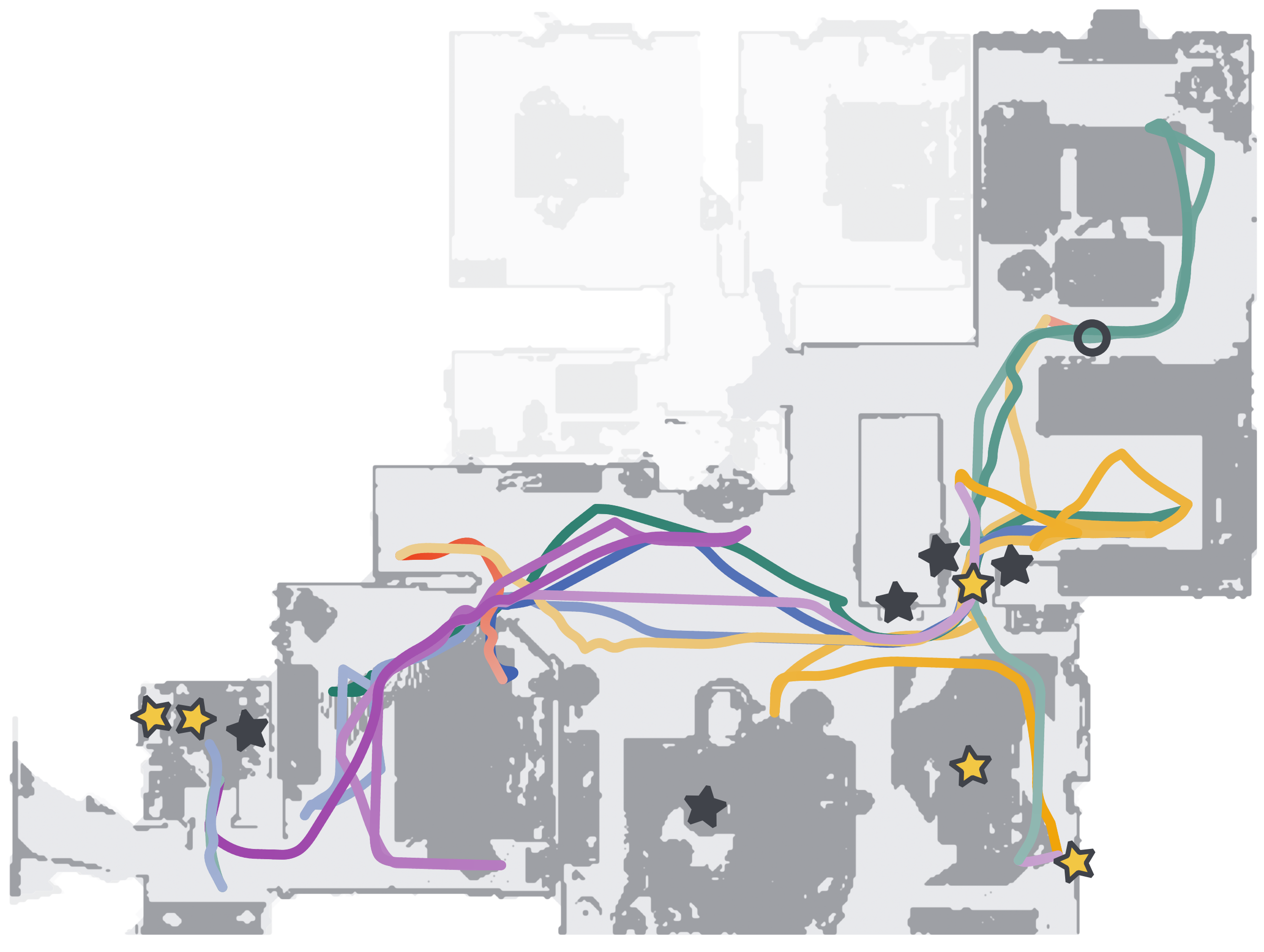}
\\[1pt]\includegraphics[width=.74\linewidth]{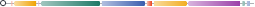}
\\[.5pt]\makebox[\linewidth]{161\,m}
\end{minipage}%
\begin{minipage}[t]{0.3333\linewidth}\centering\fontsize{6}{7}\selectfont
\makebox[\linewidth]{6/10 tasks}%
\\[.5pt]\includegraphics[width=.74\linewidth]{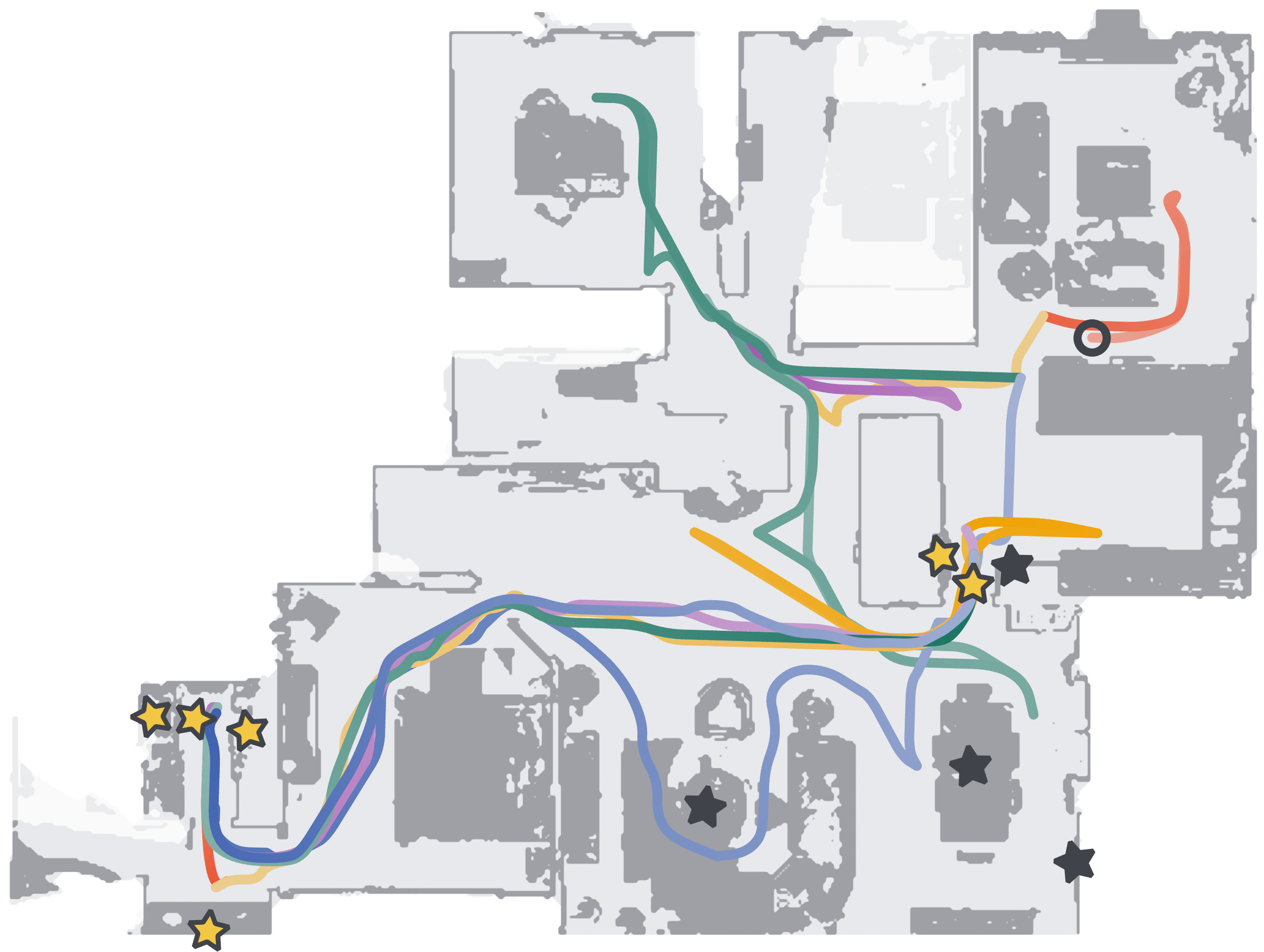}
\\[1pt]\includegraphics[width=.74\linewidth]{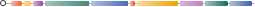}
\\[.5pt]\makebox[\linewidth]{163\,m}
\end{minipage}%
\begin{minipage}[t]{0.3333\linewidth}\centering\fontsize{6}{7}\selectfont
\makebox[\linewidth]{8/10 tasks}%
\\[.5pt]\includegraphics[width=.74\linewidth]{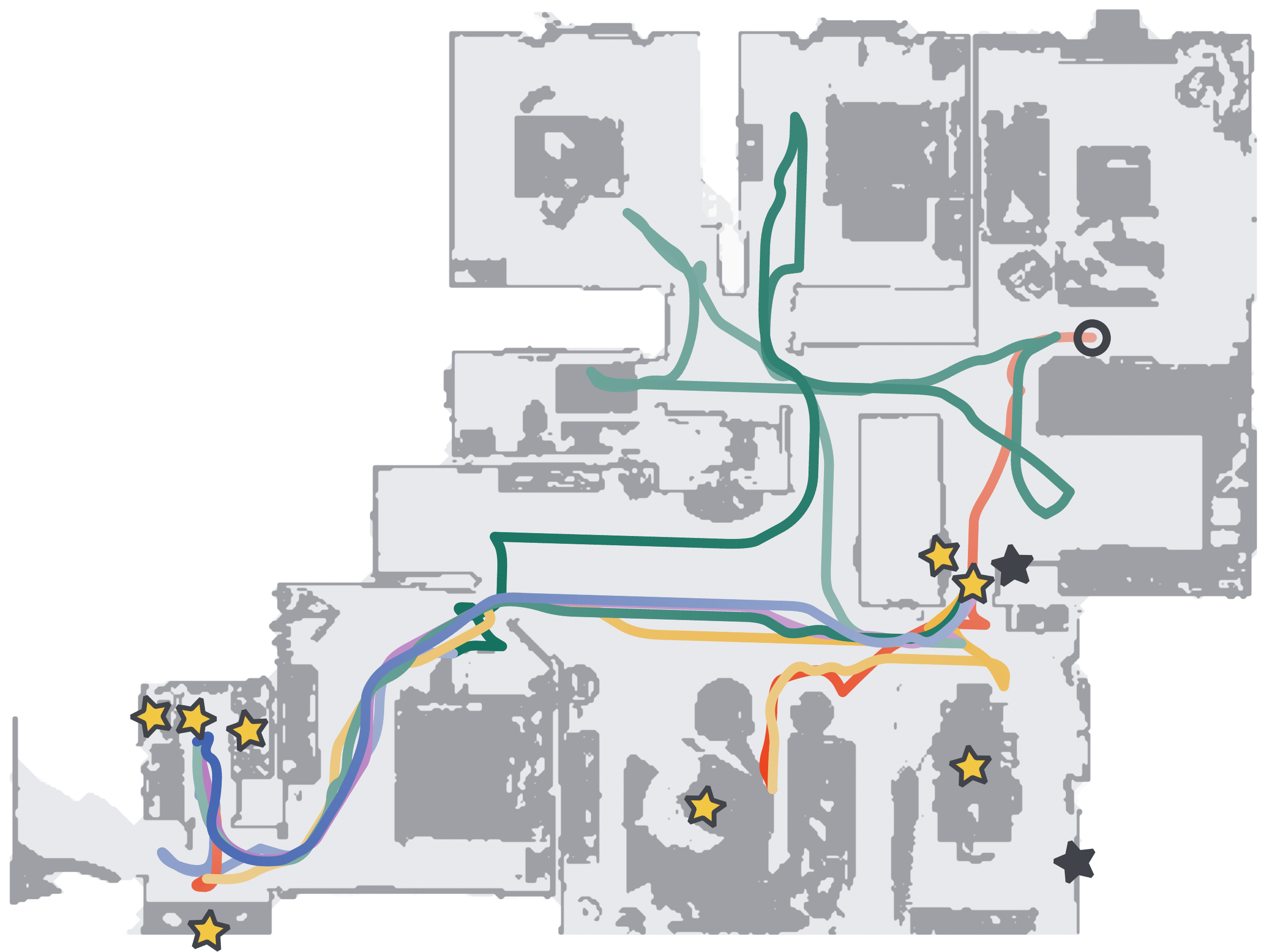}
\\[1pt]\includegraphics[width=.74\linewidth]{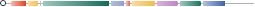}
\\[.5pt]\makebox[\linewidth]{143\,m}
\end{minipage}%
\\[8pt]
\begin{minipage}[t]{0.3333\linewidth}\centering\fontsize{6}{7}\selectfont
\makebox[\linewidth]{1/9 tasks}%
\\[.5pt]\includegraphics[width=.74\linewidth]{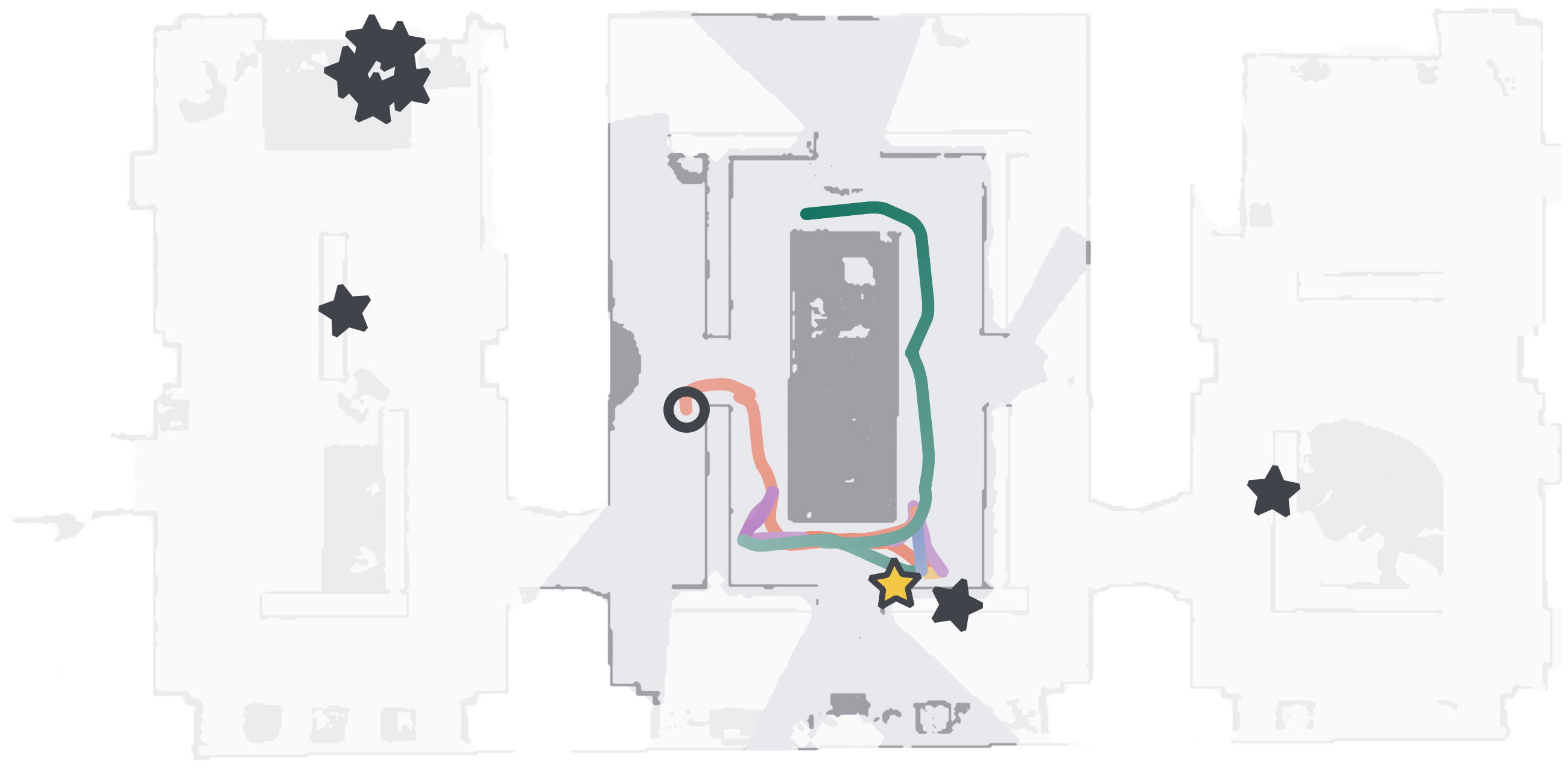}
\\[1pt]\includegraphics[width=.74\linewidth]{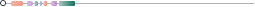}
\\[.5pt]\makebox[\linewidth]{31\,m}
\end{minipage}%
\begin{minipage}[t]{0.3333\linewidth}\centering\fontsize{6}{7}\selectfont
\makebox[\linewidth]{1/9 tasks}%
\\[.5pt]\includegraphics[width=.74\linewidth]{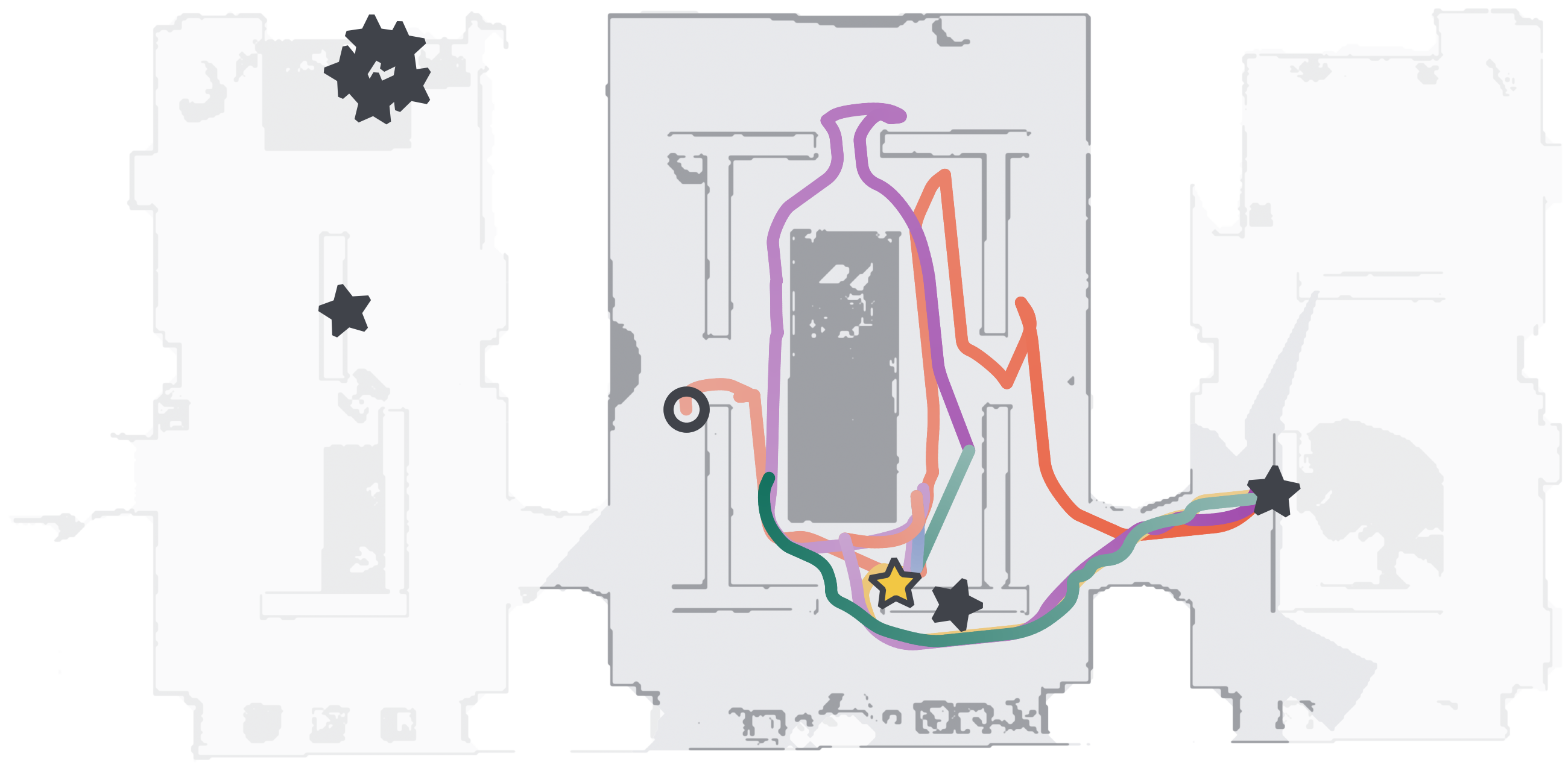}
\\[1pt]\includegraphics[width=.74\linewidth]{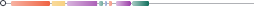}
\\[.5pt]\makebox[\linewidth]{83\,m}
\end{minipage}%
\begin{minipage}[t]{0.3333\linewidth}\centering\fontsize{6}{7}\selectfont
\makebox[\linewidth]{5/9 tasks}%
\\[.5pt]\includegraphics[width=.74\linewidth]{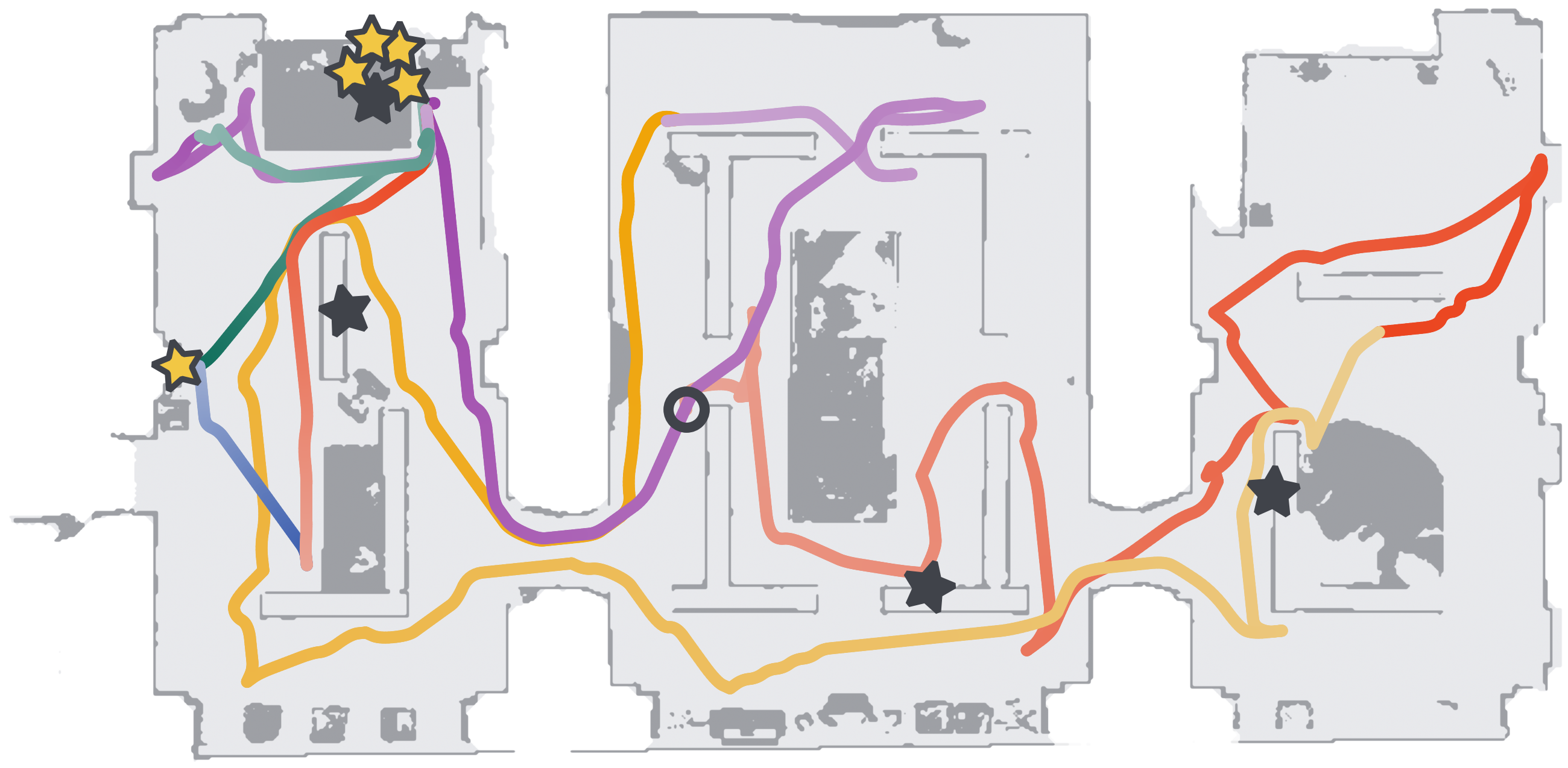}
\\[1pt]\includegraphics[width=.74\linewidth]{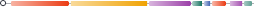}
\\[.5pt]\makebox[\linewidth]{154\,m}
\end{minipage}%
    \captionof{figure}{\textbf{Three models, one method~--} \methodname with qwen3.8-27b, gpt-6-luna, and gpt-6.1-sol (columns) on four of the 360 GOAT-Bench val\_unseen episodes (rows), chosen by the share of tasks the three models solve: one that they all solve well, two near each model's average, and one that most of them fail.
    Each map lies over a faint plan of the whole house, and the paths begin at the start point~(\startring).
    Each task's path takes the task's color and fades in with the meters walked, reaching full color only in the model that walks furthest on that task.
    Each task has one star, gold~(\goalstar{medalgold}) at the instance it found and ink~(\goalstar{goalink}) at the instance nearest the start where it missed.
    Above each map are the tasks solved; below it, each task's walk in order as a bar in the task's color, on one scale per episode, and the meters walked.
    }
    \label{fig:\currfilebase}
\end{figure*}

\end{document}